\documentclass{ieeeaccess}
\usepackage{cite}
\usepackage{amsmath,amssymb,amsfonts}
\usepackage{graphicx}
\usepackage{textcomp}
\usepackage{xcolor}
\usepackage{algorithm}
\usepackage{algpseudocode}
\usepackage{booktabs}
\usepackage{multirow}
\usepackage{adjustbox}
\usepackage{url}
\usepackage{float}
\usepackage{bm}
\usepackage[caption=false,font=footnotesize]{subfig}
\usepackage{etoolbox}
\makeatletter
\expandafter\patchcmd\csname\string\IEEEbiography\endcsname{plus 1fil}{plus 0pt}{}{\typeout{IEEEbiography patch failed}}
\makeatother

\def\BibTeX{{\rm B\kern-.05em{\sc i\kern-.025em b}\kern-.08em
    T\kern-.1667em\lower.7ex\hbox{E}\kern-.125emX}}

\begin{document}
\history{Date of publication xxxx 00, 0000, date of current version xxxx 00, 0000.}
\doi{10.1109/ACCESS.2026.XXXXXXX}

\title{Heterogeneous Graph Reinforcement Learning with Edge Pruning and Rollout Enhancement for Dual-Resource Constrained Lithography Scheduling}

\author{\uppercase{Jaejin Lee}\authorrefmark{1}, \uppercase{Woosang Cho}\authorrefmark{2}, \uppercase{Kabsoo Jang}\authorrefmark{2}, \uppercase{George Runger}\authorrefmark{2}}
 
\address[1]{Intel Corporation, Chandler, AZ 85226, USA (e-mail: jaejin.lee@intel.com)}
\address[2]{School of Computing and Augmented Intelligence, Arizona State University, Tempe, AZ 85281, USA}

\markboth
{Heterogeneous Graph Reinforcement Learning with Edge Pruning and Rollout Enhancement for Dual-Resource Constrained Lithography Scheduling}
{Heterogeneous Graph Reinforcement Learning with Edge Pruning and Rollout Enhancement for Dual-Resource Constrained Lithography Scheduling}

\corresp{Corresponding author: Jaejin Lee (e-mail: jaejin.lee@intel.com).}

\begin{abstract}
Lithography is the most capital-intensive stage in semiconductor manufacturing, and lithography scheduling is crucial to optimizing the manufacturing process. It requires efficiently pairing machines and reticles to minimize makespan under dual-resource constraints (DRC), where sequence-dependent transfer and setup penalties further complicate the problem. Exact methods such as mixed-integer programming and constraint programming (CP) perform well on small and medium instances but fail to scale within realistic time spans for industrial-size problems. We propose a graph reinforcement learning framework that learns a dispatching policy delivering high-quality solutions within a realistic time frame. A heterogeneous Graph Attention Network over job, machine, and reticle nodes is trained via heuristic-anchored parallel episodic rollout, which generates diverse trajectories by anchoring each episode's initial steps to different heuristic dispatches. A reticle-edge pruning strategy restricts reticle–reticle edges to only those relevant to current decisions, reducing complexity. Trained on 20- and 50-job instances, the resulting policy is evaluated on 120 benchmark instances from 20 to 200 jobs. The greedy policy runs orders of magnitude faster than CP, while rollout decoding, at additional computation within the same 120\,s budget, reaches within 1.0–4.8\% of CP solutions on 20- and 50-job instances and, on industrial-size 200-job instances four times larger than any seen during training, surpasses the best CP solution found within its time budget by up to 16.0\%. An ablation isolating reticle-edge pruning as the decisive factor improves the 200-job high-mix gap from +30.7\% to +0.8\% without retraining.
\end{abstract}


\titlepgskip=-15pt

\maketitle

\section{Introduction}

Lithography is the most capital-intensive stage in semiconductor
manufacturing, with a single extreme ultraviolet (EUV) system costing
over \$200 million~\cite{asml2024annual}. Because fabs operate only a
limited number of these tools, the lithography step is frequently the
bottleneck in wafer fabrication~\cite{lee2002bottleneck, lee2024lithography},
and its scheduling directly affects fab throughput, equipment
utilization, and overall profitability.

The lithography scheduling problem is characterized by dual-resource constraints (DRC), where each wafer lot requires the simultaneous availability of both a qualified lithography machine and a compatible reticle (photomask)~\cite{ham2018scheduling, monch2011simulation}. The problem is further complicated by sequence-dependent reticle transfer and setup times. When reticles move between machines or machines switch between reticles, additional time is required for physical transportation and recalibration. As a result, scheduling decisions must coordinate two heterogeneous resource types while accounting for qualification constraints and sequence-dependent penalties, creating a challenging combinatorial optimization problem.

In practice, lithography schedules must be generated within extremely tight time windows to support real-time production control and dispatching decisions in highly dynamic wafer fabrication environments~\cite{ham2017scheduling,fowler2002operations, monch2011simulation} due to equipment failures, rush orders, yield issues, and other dynamic manufacturing events. Traditional optimization approaches, including mixed-integer programming (MIP)~\cite{ham2016twophase, klemmt2010multistage, milpga_litho} and constraint programming (CP)~\cite{ham2018scheduling, cp_litho_rolling}, can produce high-quality solutions for small instances but often become computationally prohibitive at industrial scales involving hundreds of jobs and reticles.

Recent advances in deep reinforcement learning (RL) for combinatorial
optimization have demonstrated strong performance on routing
problems~\cite{vinyals2015pointer, bello2017neural, kool2018attention,
nazari2018reinforcement, kwon2020pomo, kwon2021matrix, choo2022simulation,
hottung2022efficient, grinsztajn2024winner} and job shop scheduling
problems~\cite{zhang2020l2d, park2021schedulenet, lee2024attention,
song2023fjsp, wang2023fjsp, lei2022multi}, often producing high-quality
solutions with inference times of only a few seconds; see~\cite{kayhan2023rl_survey}
for a comprehensive survey. These methods, however, primarily address
single-resource contention. Dual-resource constrained scheduling has
received limited attention, with only a small number of RL studies
addressing robot-- or worker--machine pairing~\cite{luo2023mtmarl, hu2025grldrc}.
Lithography scheduling introduces fundamentally different challenges
from these formulations. Reticles possess physical locations, incur
sequence-dependent transfer and setup times, and may exist in inventories
containing up to hundreds of reticles.

The past two years have produced a rapid succession of learning-based schedulers for the photolithography area. Deenen et al.~\cite{cp_litho_rolling} extended CP to stochastic
photolithography environments through rolling-horizon rescheduling, and
Huang et al.~\cite{datadriven_litho2024} derived composite dispatching
rules via NSGA-II with data envelopment analysis. On the learning side,
Jin and Wu~\cite{tdqn_litho} proposed a two-stage deep Q-network in which
a policy-level network allocates objective weights while an
execution-level network selects a dispatching rule, and Wu et
al.~\cite{wu2026itddqn} coupled a Transformer feature-enhancement module
with double deep Q-networks for real-time lithography dispatching.
Jiang et al.~\cite{qpso_lithoetch} combined Q-learning with
multi-objective particle swarm optimization for coordinated
photolithography--etching scheduling, and Cho et
al.~\cite{graphrl_litho} applied a graph-based RL policy to dynamic
photolithography scheduling in display manufacturing.

Despite this momentum, these methods share a common ceiling: they either
\emph{select among predefined dispatching rules} rather than assigning
jobs directly to machine--reticle pairs, or they omit the
sequence-dependent transfer and setup penalties that dominate reticle
logistics, and none of them demonstrate that a single trained policy
transfers to instance sizes larger than those it was trained on.
To the best of our knowledge, no
existing RL method addresses the full DRCLSP with simultaneous
job--machine--reticle assignment, sequence-dependent setup and transfer
penalties, and size generalization to industrial-scale instances.

To address these challenges, we propose a graph-based reinforcement
learning framework for the DRCLSP. Our central contribution is
\emph{problem-aware graph design}: we show that what a heterogeneous
scheduling graph \emph{omits} matters as much as what it encodes, and
that the resulting policy transfers to instances four to six times
larger, in jobs, machines, and reticles, than any it was trained on.
This central idea is realized through four specific contributions:

\begin{itemize}
\item \textbf{Reticle-Edge Pruning:} We introduce a graph de-noising strategy to reduce complexity of the graph, i.e., we keep only active reticle--reticle edges relevant to current dispatching decisions. This reduces the reticle--reticle edge block from 39,800 (200 reticles, 200-job high-mix) to a mean of 26,242 active edges, a 34\% reduction. It improves the gap to CP from $+30.7\%$ to $+0.8\%$.

\item \textbf{Heuristic-Anchored parallel episodic rollout (HAPER):} REINFORCE's episodic reward yields high-variance gradients, which in combinatorial optimization are commonly reduced using multiple diverse trajectories per instance as a shared baseline. Unlike routing problems, the DRCLSP has no natural symmetry to guarantee this diversity, so independently sampled rollouts collapse onto similar sequences as training progresses. We instead anchor the first few dispatch decisions of each rollout to a distinct heuristic rule, manufacturing diverse trajectories before the learned policy takes over.

\item \textbf{Rollout in Inference:} We integrate the rollout algorithm during inference, using the learned policy as a base heuristic, and propose a truncated $(\alpha,\beta,\gamma)$ variant that keeps the search within a fixed wall-clock budget. Across all 12 test configurations, this reduces the gap to CP by a further $4.1$--$12.5$ percentage points relative to greedy decoding, while remaining inside the 120\,s budget imposed on CP.

\item \textbf{Generalization:} We demonstrate that a policy trained only on 20- and 50-job instances generalizes effectively to substantially larger instances never seen during training. With rollout decoding, it surpasses CP's best solution on 100-job low-mix instances by up to $4.6\%$, and on all three 200-job mix levels by up to $16.0\%$.
\end{itemize}

Experimental results demonstrate that the proposed approach produces high-quality schedules within practical computation times and generalizes effectively to large-scale lithography scheduling problems. The remainder of this paper is organized as follows. Section~\ref{sec:related} reviews related work in scheduling optimization and reinforcement learning. Section~\ref{sec:problem} formalizes the dual-resource constrained lithography scheduling problem and its Markov decision process formulation. Section~\ref{sec:method} presents the proposed graph neural network architecture and a parallel episodic rollout based training methodology. Section~\ref{sec:results} reports the experimental results, and Section~\ref{sec:conclusion} concludes the paper.

\section{Related Work}\label{sec:related}

Lithography scheduling has been studied as a combinatorial optimization problem since the early 2000s. The problem is characterized by dual-resource constraints (DRC), where each job requires simultaneous access to both a lithography machine and a compatible reticle, with sequence-dependent setup and transfer times coupling the two resource types. Because the resulting combinatorial structure is NP-hard, most prior work has pursued decomposition strategies to achieve tractability at the cost of solution quality. Mixed-integer programming (MIP) formulations~\cite{ham2018scheduling} model the full coupling but prove tractable only for small instances. Klemmt et al.~\cite{klemmt2010multistage} decomposed the photolithography planning problem across four stages, optimizing throughput, setup costs, and utilization balance independently at each stage. Ham and Cho~\cite{ham2016twophase} similarly decoupled assignment and sequencing into two phases, trading solution quality for scalability, and MILP models for makespan minimization have been combined with genetic algorithms to handle larger instances~\cite{milpga_litho}. A common limitation of these decomposition approaches is that they break the tight coupling between machine and reticle decisions, which often leads to suboptimal schedules.

The most complete exact treatment of the DRCLSP is due to Ham~\cite{ham2018scheduling}, who formulated the problem with simultaneous job--machine--reticle assignment, sequence-dependent setup times, and location-dependent reticle transfer times, and demonstrated that constraint programming (CP) can prove optimality for instances up to 200 jobs within short time limits. This benchmark formulation and instance generator serve as the basis for our experimental evaluation. Recent CP-based work has extended this paradigm to stochastic photolithography environments with dynamic job arrivals, uncertain processing times, and random machine breakdowns via rolling horizon rescheduling~\cite{cp_litho_rolling}.

Metaheuristic and data-driven approaches have also been explored. Fanjul-Peyro et al.~\cite{fanjulpeyro2019models} studied unrelated parallel machine scheduling with auxiliary resources using a memetic algorithm, and data-driven composite dispatching rules optimized via NSGA-II with data envelopment analysis have been proposed for multi-objective photolithography scheduling~\cite{datadriven_litho2024}. However, these formulations typically lack the dual-resource reticle coupling central to lithography scheduling, and none provide sub-second inference at industrial scale or generalize across problem sizes without resolving each instance independently.

Deep reinforcement learning (RL) has been increasingly applied to combinatorial optimization, starting with pointer networks~\cite{vinyals2015pointer} and REINFORCE-trained architectures~\cite{bello2017neural, williams1992reinforce} for routing problems. Transformer-based models such as the attention model~\cite{kool2018attention} and POMO~\cite{kwon2020pomo} achieved strong results on TSP and VRP by exploiting permutation symmetry~\cite{kwon2020pomo, choo2022simulation}, active search~\cite{hottung2022efficient}, and population-based training~\cite{grinsztajn2024winner}. However, these routing methods do not address the structured resource constraints that arise in DRC scheduling.

For machine scheduling, RL with graph neural networks (GNNs) and transformers
has emerged as the dominant state representation. Zhang et al.~\cite{zhang2020l2d}
pioneered GNN-based policy learning for job shop scheduling (JSP), and
subsequent work extended this to heterogeneous message passing
~\cite{park2021schedulenet}, attention-based architectures~\cite{lee2024attention},
and flexible job shop variants with heterogeneous graphs~\cite{song2023fjsp,
wang2023fjsp, lei2022multi}. RL has also been applied to parallel machine
~\cite{lang2024parallel}, flow shop~\cite{pan2021flowshop}, and dynamic
scheduling~\cite{liu2022dynamic} problems, with curriculum learning showing
promise for generalization~\cite{iklassov2023curriculum}; see Kayhan and
Yildiz~\cite{kayhan2023rl_survey} for a comprehensive survey. These methods,
however, address single-resource contention and do not model dual-resource
coupling.

RL has recently been extended to dual-resource constrained (DRC) scheduling with robot-- or worker--machine pairing~\cite{luo2023mtmarl, hu2025grldrc}. These DRC studies typically treat the second resource as a robot or human operator with skill levels and fatigue effects. The lithography problem differs fundamentally: the second resource is a reticle with physical location, sequence-dependent transfer times between machines, and setup times for reticle changeovers---constraints that have no analogue in worker-based DRC formulations.

Within semiconductor manufacturing more broadly, RL has been applied to dispatching in wafer fabrication~\cite{waschneck2018optimization, park2020semiconductor}, diffusion furnace batch scheduling~\cite{wang2024semiconductor}, and scheduling within production plans using deep Q-networks~\cite{lee2022drl}. For the photolithography area specifically, a growing body of RL-based work has emerged. Zhang et al.~\cite{zhang2023rl_litho} embedded a tabular Q-learning agent in a discrete event simulation to dynamically select among predefined dispatching rules for photolithography with reentrant visits. A two-stage deep Q-network framework~\cite{tdqn_litho} was proposed in which a policy-level network allocates weights across multiple objectives while an execution-level network selects dispatching rules for the lithography area. Wu et al.~\cite{wu2026itddqn} integrated a Transformer-based feature enhancement module with double deep Q-networks for real-time lithography scheduling, improving makespan and on-time delivery over heuristic baselines. These approaches share two key limitations: they select among predefined dispatching rules rather than directly assigning jobs to machine--reticle pairs, and they do not model the dual-resource coupling with sequence-dependent transfer and setup penalties. Q-learning has also been combined with multi-objective particle swarm optimization for coordinated photolithography-etching scheduling~\cite{qpso_lithoetch}.

The most closely related RL work is a graph-based framework for dynamic photolithography scheduling in display manufacturing~\cite{graphrl_litho} that considers mask locations, machine statuses, and transfer times. However, that work addresses display production rather than the semiconductor DRCLSP, does not model sequence-dependent setup times for reticle changeovers, and does not demonstrate size generalization.

Table~\ref{tab:related} summarizes the positioning of our work relative to prior approaches. To the best of our knowledge, no prior RL work addresses the full DRCLSP as formulated by Ham~\cite{ham2018scheduling}, with simultaneous job--machine--reticle assignment, sequence-dependent setup times, and location-dependent reticle transfer penalties at industrial scale. This paper addresses that gap directly.

\begin{table}[t]
\centering
\caption{Comparison of photolithography scheduling approaches. DRC = dual-resource constraints; Seq-dep = sequence-dependent setup/transfer times; Gen. = size generalization (train on small, test on large). A dash (--) indicates the feature is not addressed or not reported; n/r = the largest instance size solved is not clearly reported.}
\label{tab:related}
\footnotesize
\setlength{\tabcolsep}{3.5pt}
\renewcommand{\arraystretch}{1.15}
\begin{tabular}{@{}lcccccc@{}}
\toprule
\textbf{Prior Study} & \textbf{DRC} & \textbf{Seq-dep} & \textbf{Approach} & \textbf{Scale} & \textbf{Gen.}  \\
\midrule
Klemmt et al.~\cite{klemmt2010multistage}  & Partial & -- & Multistage MIP  & n/r & -- \\
Ham \& Cho~\cite{ham2016twophase}          & \checkmark & \checkmark & MIP/Heuristic  & $\leq$200 & -- \\
Chen et al.~\cite{milpga_litho}            & \checkmark & \checkmark & MILP+GA         & n/r       & --  \\
Ham~\cite{ham2018scheduling}               & \checkmark & \checkmark & CP             & $\leq$200 & --  \\
Deenen et al.~\cite{cp_litho_rolling}      & \checkmark & \checkmark & CP (stochastic) & n/r      & --  \\
Huang et al.~\cite{datadriven_litho2024}   & --      & \checkmark  & NSGA-II         & n/r       & --  \\
\midrule
Zhang et al.~\cite{zhang2023rl_litho}      & --      & --         & RL+Q-learning   & n/r       & --  \\
TDQN~\cite{tdqn_litho}                     & --      & \checkmark & RL+DQN          & Medium    & --  \\
Wu et al.~\cite{wu2026itddqn}              & --      & \checkmark & RL+Transformer  & Medium    & --  \\
Jiang et al.~\cite{qpso_lithoetch}         & --      & \checkmark & RL+PSO          & n/r       & -- \\
Graph-RL~\cite{graphrl_litho}              & Partial & Partial    & RL+GNN          & Medium    & --  \\
\midrule
\textbf{Ours}                              & \checkmark & \checkmark & \textbf{RL+GNN} & $\bm{\leq}$\textbf{200} & \checkmark  \\
\bottomrule
\end{tabular}
\end{table}

\section{Problem Definition}
\label{sec:problem}
\subsection{Dual-Resource Constrained Lithography Scheduling}
\label{sec:drclsp}

\begin{figure*}[t]
\centering
\includegraphics[width=\textwidth]{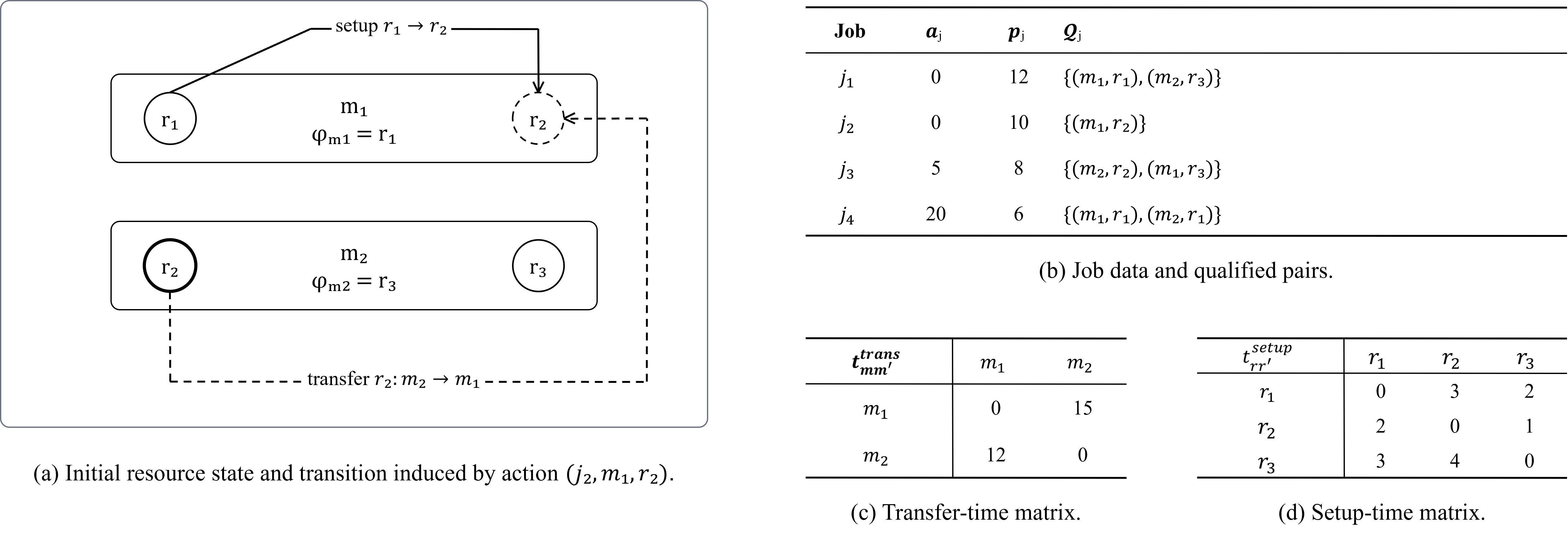}

\vspace{3mm}

\includegraphics[width=0.62\textwidth]{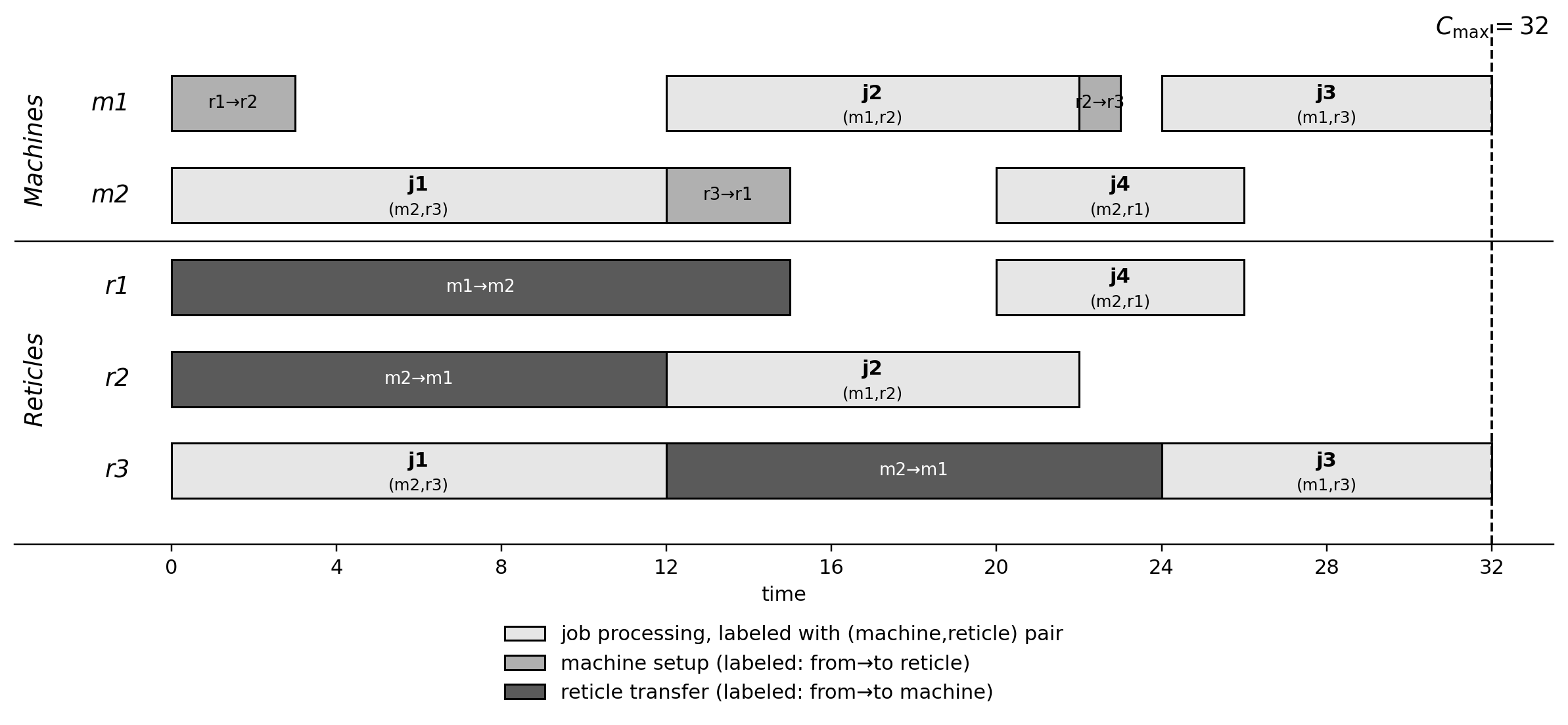}

\vspace{1mm}
{\footnotesize (e) Gantt chart of one complete feasible schedule.}

\caption{Illustrative DRCLSP instance. (a) specifies the initial
reticle locations and machine last-reticle states, together with the
illustrative candidate dispatch action \((j_2,m_1,r_2)\). The dashed
\(r_2\) in \(m_1\) is not an initial reticle location; it denotes the
hypothetical destination of reticle \(r_2\) if job \(j_2\) is processed on
machine \(m_1\) using reticle \(r_2\). (b) lists job arrival times,
processing times, and qualified machine--reticle pairs. Panels (c) and (d)
report the transfer-time and setup-time matrices used in the timing
constraints. (e) shows a complete feasible schedule on both resource
types, with setup and transfer delays shaded; each job appears on one
machine timeline and one reticle timeline over the identical interval,
which is the dual-resource coupling. The transfer of \(r_2\)
(\(t^{\mathrm{trans}}_{m_2m_1}=12\)) delays \(S_{j_2}\) to 12,
continuing the worked example of panel~(a).}
\label{fig:illustrative_drclsp_instance}
\end{figure*}

We define the dual-resource constrained lithography scheduling problem
(DRCLSP) following Ham~\cite{ham2018scheduling}. Let
$\mathcal{J}=\{1,\ldots,J\}$, $\mathcal{M}=\{1,\ldots,M\}$, and
$\mathcal{R}=\{1,\ldots,R\}$ denote the sets of jobs, machines, and
reticles, respectively. Each job $j\in\mathcal{J}$ is characterized by
processing time $p_j\in\mathbb{Z}_{+}$ and arrival time
$a_j\in\mathbb{Z}_{\geq 0}$.
Each job has a set of qualified machine--reticle pairs
$\mathcal{Q}_j\subseteq \mathcal{M}\times\mathcal{R}$; an operation can
only be executed on a pair $(m,r)\in\mathcal{Q}_j$. Two types of
resource-transition delays are considered. If reticle $r$ moves from
machine $m$ to machine $m'$, a transfer time
$t^{\mathrm{trans}}_{mm'}\in\mathbb{Z}_{\geq 0}$ is incurred. If a
machine switches from reticle $r$ to reticle $r'$, a setup time
$t^{\mathrm{setup}}_{rr'}\in\mathbb{Z}_{\geq 0}$ is incurred. The
initial location of each reticle is given by
$\theta_r\in\mathcal{M}$, and the last reticle used by each machine is
given by $\varphi_m\in\mathcal{R}$; both are required to compute
transfer and setup times at the start of the planning horizon and are
illustrated in Figure~\ref{fig:illustrative_drclsp_instance}.

Feasible action candidates are constructed by assigning every job
$j$ to exactly one qualified pair $(m_j,r_j)\in\mathcal{Q}_j$. At each
decision step, the scheduler selects exactly one such candidate from
the feasible action set, determining its start time $S_j$ and
completion time $C_j=S_j+p_j$. This process repeats until all jobs
are scheduled. The objective is
\begin{equation}
\min C_{\max}, \qquad C_{\max}=\max_{j\in\mathcal{J}} C_j,
\label{eq:makespan_objective}
\end{equation}
where $C_{\max}$ is the completion time of the last job to finish.
The illustrative example in Figure~\ref{fig:illustrative_drclsp_instance}
demonstrates one dispatch decision in the sequential representation.
A full mixed-integer programming (MIP) formulation can be found in~\cite{ham2018scheduling}. We omit the detailed formulation as it is beyond the scope of this study.

\subsection{Markov Decision Process Formulation}\label{sec:mdp}

We model the scheduling problem as a deterministic Markov Decision Process
\begin{equation}
\langle \mathcal{S}, \mathcal{A}, P, \rho, \gamma_{\mathrm{disc}} \rangle,
\label{eq:mdp_tuple}
\end{equation}
where $\mathcal{S}$, $\mathcal{A}$, $P$, $\rho$, and $\gamma_{\mathrm{disc}}$
denote the state space, action space, transition function, reward function,
and discount factor, respectively.

\textbf{State:}
At decision step $t$, the system state $s_t$ consists of feature vectors
for each entity: job features $\mathbf{x}_j^{\mathrm{job}} \in \mathbb{R}^{8}$,
machine features $\mathbf{x}_m^{\mathrm{mach}} \in \mathbb{R}^{8}$,
reticle features $\mathbf{x}_r^{\mathrm{ret}} \in \mathbb{R}^{8}$,
and global context $\mathbf{g}_t \in \mathbb{R}^{7}$. Full feature
definitions are provided in the Appendix (Tables
\ref{tab:job_features}--\ref{tab:global_features}).
These vectors are embedded into a graph representation for neural
network processing (Section~\ref{sec:method}).

\textbf{Action:}
At decision step $t$, let
$\mathcal{J}^{\mathrm{wait}}_t \subseteq \mathcal{J}$ denote the jobs
that have arrived and are not yet scheduled. The dispatch action set is
\begin{equation}
\begin{aligned}
\mathcal{A}^{\mathrm{disp}}(s_t)
=
\Bigl\{
(j,m,r):
&\; j\in\mathcal{J}^{\mathrm{wait}}_t, \\
&\; (m,r)\in\mathcal{Q}_j, \\
&\; m \text{ and } r \text{ are free at } t
\Bigr\}.
\end{aligned}
\end{equation}
A SKIP action is included when at least one future event exists, such as
a job arrival or a resource becoming available. Selecting SKIP advances
the clock to the earliest such event without dispatching a job:
\begin{equation}
\mathcal{A}(s_t)
=
\mathcal{A}^{\mathrm{disp}}(s_t)
\cup
\{\mathrm{SKIP}\}.
\end{equation}

\textbf{Transition:}
The transition is deterministic: taking action $a_t$ in state
$s_t$ leads to a unique successor state $s_{t+1}$.

\textbf{Reward:}
The reward function $\rho$ encourages makespan minimization; at each
step, $r_t = \rho(s_t, a_t)$ is given by
\begin{equation}
r_t =
\begin{cases}
-C_{\max}(s_T) & t = T \text{ (terminal step)}, \\
-c_{\mathrm{skip}} & a_t = \mathrm{SKIP},\ t < T, \\
0 & \text{otherwise},
\end{cases}
\label{eq:reward_step}
\end{equation}
where $C_{\max}(s_T)$ is the makespan of the completed schedule and
$c_{\mathrm{skip}} > 0$ is a small penalty to discourage excessive
skipping.

\section{Methodology}
\label{sec:method}

\begin{figure*}[t]
\centering
\includegraphics[width=\textwidth]{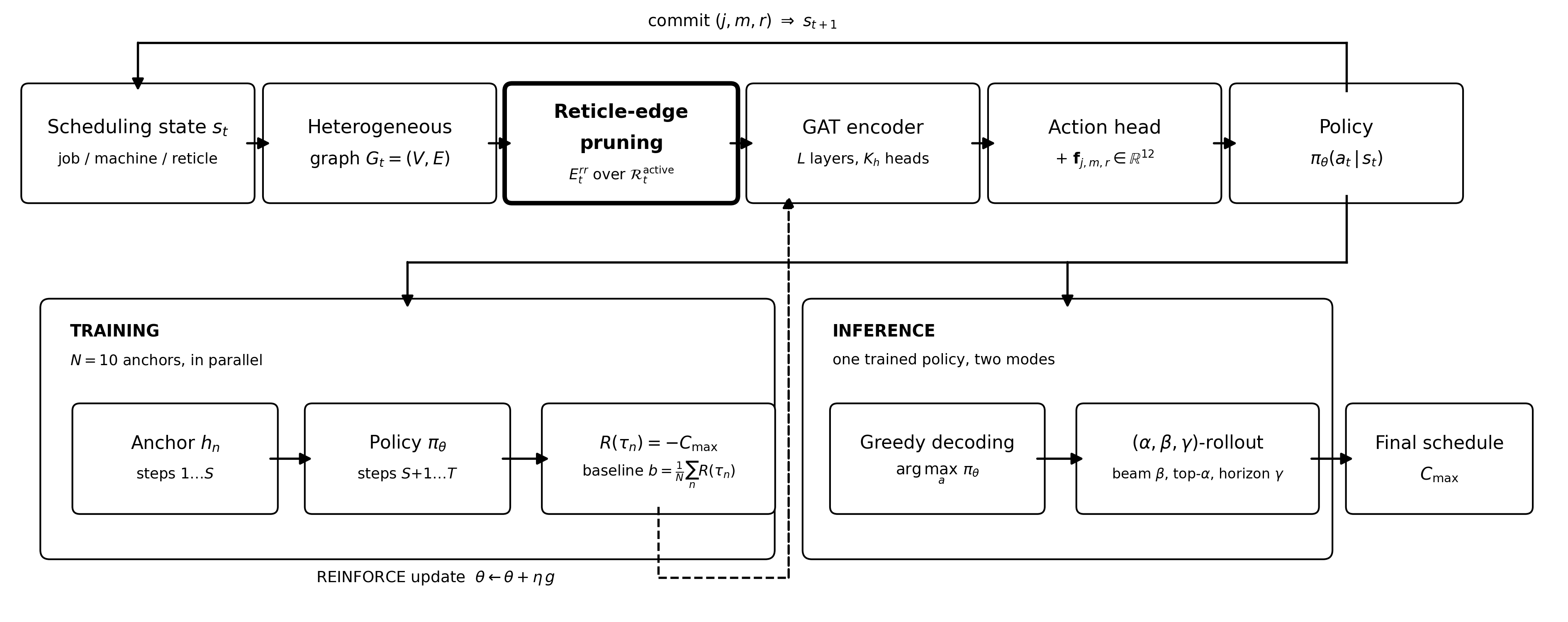}
\caption{End-to-end flow of the proposed framework. The top band is the
per-decision loop: the scheduling state is encoded as a heterogeneous
graph, reticle--reticle edges are pruned to the active reticle set
(bold, the core contribution), a GAT produces node embeddings, and the
action head scores every feasible job--machine--reticle triple before
one action is committed and the state advances. The bottom-left panel
shows training, in which the first $S$ dispatch decisions of each of the
$N=10$ parallel rollouts are anchored to a distinct dispatching
heuristic and the policy is updated by REINFORCE against the shared
baseline of~\eqref{eq:reinforce_simple}. The bottom-right panel shows
inference, in which the same trained policy is deployed either by greedy
decoding or by the $(\alpha,\beta,\gamma)$-rollout decoder.}
\label{fig:framework}
\end{figure*}

The state and action spaces of this MDP grow combinatorially with the number of jobs, machines, and reticles.
A function-approximation-based
policy $\pi_\theta(a_t \mid s_t)$~\cite{sutton2018reinforcement} is therefore required, one that
generalizes across problem instances and sizes.
Figure~\ref{fig:framework} gives an end-to-end overview of the
proposed framework. At every decision step, the scheduling state is
encoded as a heterogeneous graph, reticle--reticle edges are pruned to
the currently active reticle set, a GAT encoder produces node
embeddings, and the action head scores all feasible
job--machine--reticle candidates, from which one action is committed
and the state advances. During training (bottom left), $N=10$ parallel
rollouts anchored to distinct dispatching heuristics feed a REINFORCE
update against a shared baseline, while at inference (bottom right)
the same trained policy is deployed through either greedy decoding or
the $(\alpha,\beta,\gamma)$-rollout decoder. The remainder of this
section details each component in turn.

\subsection{Heterogeneous Graph Neural Network}\label{sec:gnn}
\begin{figure*}[t]
\centering
\includegraphics[width=\textwidth]{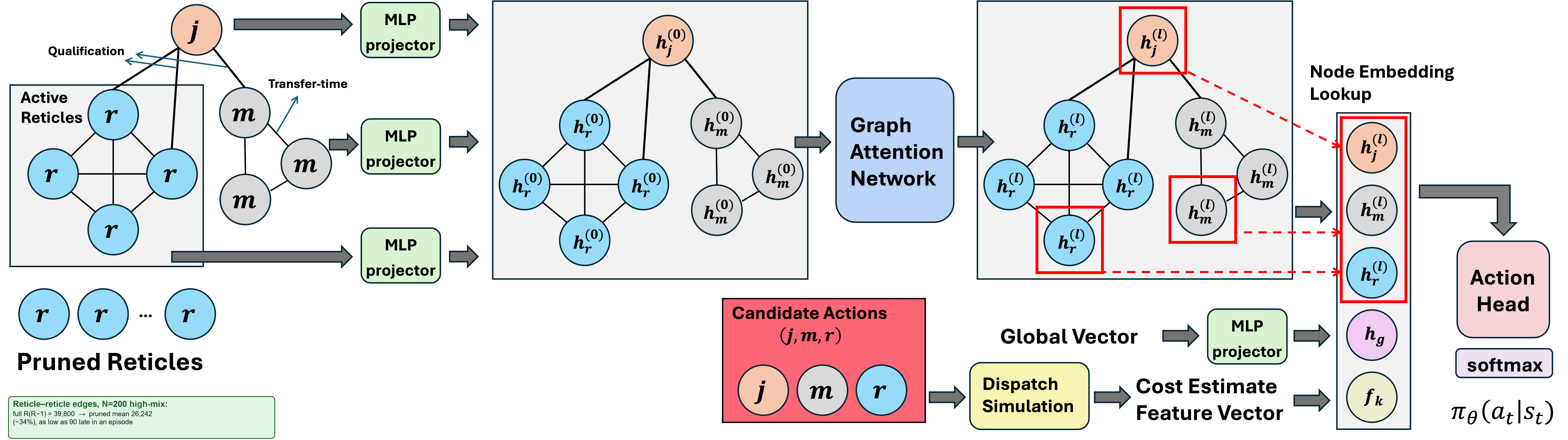}
\caption{Architecture of the proposed edge-pruned heterogeneous graph reinforcement learning policy network.}
\label{fig:architecture}
\end{figure*}

The scheduling state $s_t$ in Section~\ref{sec:mdp} is not a flat vector but a collection of
heterogeneous, interacting entities: jobs compete for qualified (machine, reticle) pairs, machines contend for reticles, and reticles must physically relocate between machines.
We represent this structure as a heterogeneous graph and learn relational dependencies with a
Graph Attention Network (GAT)~\cite{velickovic2018graph}.
Figure~\ref{fig:architecture} details this network: type-specific MLP
projectors embed the raw job, machine, and reticle features, message
passing runs over the pruned graph in which only active reticles
participate, and the resulting node embeddings are combined with
per-action cost features in the action head to produce
$\pi_\theta(a_t \mid s_t)$.

\subsubsection{Graph Construction}
\label{sec:graph_construction}
We represent the state as a heterogeneous graph ${G}_t = (V, E)$ with three different types of nodes and four different types of edges.
The node set consists of job, machine, and reticle vertices $V = V^{\mathrm{job}} \cup V^{\mathrm{mach}} \cup V^{\mathrm{ret}}$.
The edge types are: job-to-machine and job-to-reticle edges encoding qualification (an edge $(j, m)$ exists if $\exists\, r: (m,r) \in \mathcal{Q}_j$, and similarly for job-to-reticle), machine-to-machine edges encoding transfer-time coupling, and reticle-to-reticle edges encoding setup-time coupling. This connectivity allows message passing to propagate both resource-availability and qualification-conflict signals simultaneously through the network.

\subsubsection{Reticle-Edge Pruning}
\label{sec:edge_pruning}

The fully-connected reticle$\leftrightarrow$reticle edge block contains
$R(R-1)$ edges, which grows quadratically with the number of reticles.
This dense connectivity includes many reticles that are not relevant
to current scheduling decisions, potentially diluting the attention
signal. We address this with a pruning strategy that restricts
reticle--reticle edges to only currently relevant ones.

We define the \emph{active reticle set} as reticles that are either needed by waiting jobs or currently in use:
\begin{equation}
\mathcal{R}^{\mathrm{active}}_t = \{r \in \mathcal{R} : r \text{ needed by waiting jobs or busy}\}
\label{eq:active_reticles}
\end{equation}
and restrict reticle--reticle edges to only active reticles:
\begin{equation}
E^{rr}_t = \{(r, r') : r, r' \in \mathcal{R}^{\mathrm{active}}_t, r \neq r'\}.
\label{eq:active_edges}
\end{equation}
Since the active set is typically much smaller than the full reticle inventory, this significantly reduces edge complexity while preserving all relevant reticle interactions for current decisions.

\subsubsection{Node Embedding}
\label{sec:node_embed}
Each node type has a dedicated two-layer MLP projector mapping raw
features to hidden dimension $H$:
\begin{equation}
\mathbf{h}_v^{(0)} = W_2^{\tau(v)}\,\sigma\!\bigl(W_1^{\tau(v)}\,
    \mathbf{x}_v + \mathbf{b}_1^{\tau(v)}\bigr) + \mathbf{b}_2^{\tau(v)},
\label{eq:node_embed}
\end{equation}
where $\tau(v)$ denotes the type of node $v$ (job, machine, or reticle), and nodes of the same type share the same MLP parameters, with $\sigma = \mathrm{ReLU}$.
Input dimensions follow the state-feature definitions in
Tables~\ref{tab:job_features}--\ref{tab:global_features}:
\begin{equation}
W_1^{\mathrm{job}} \in \mathbb{R}^{H\times 8},\qquad
W_1^{\mathrm{mach}} \in \mathbb{R}^{H\times 8},\qquad
W_1^{\mathrm{ret}} \in \mathbb{R}^{H\times 8}.
\end{equation}
The global context vector \(\mathbf{g}_t \in \mathbb{R}^{7}\) is embedded
by an independent two-layer MLP,
\begin{equation}
\mathbf{h}_g =
W_{g,2}\,\sigma\!\left(W_{g,1}\mathbf{g}_t+\mathbf{b}_{g,1}\right)
+\mathbf{b}_{g,2},
\qquad
W_{g,1}\in\mathbb{R}^{H\times 7},
\end{equation}
to produce \(\mathbf{h}_g\in\mathbb{R}^H\).
The global embedding does not participate in graph message passing; it is
concatenated directly into the action-scoring head
(Section~\ref{sec:scoring}).

\subsubsection{Message Passing}
\label{sec:gnn_mp}
Message passing proceeds through $L$ Graph Attention Network
(GAT)~\cite{velickovic2018graph} layers with $K_h$ attention heads
and residual connections.
For each head $k$ and node $v$, a shared linear transform
$\mathbf{W}^{(k)} \in \mathbb{R}^{(H/K_h)\times H}$ is applied to
both the target and each neighbor $u \in \mathcal{N}(v)$, with
attention coefficient:
\begin{equation}
\begin{aligned}
e_{vu}^{(k)} &=
\mathrm{LeakyReLU}\!\Bigl(
\mathbf{a}^{(k)\top}
\bigl[
\mathbf{W}^{(k)}\mathbf{h}_v^{(\ell-1)} \;\|\;
\mathbf{W}^{(k)}\mathbf{h}_u^{(\ell-1)}
\bigr]
\Bigr), \\
\alpha_{vu}^{(k)} &=
\frac{\exp\!\bigl(e_{vu}^{(k)}\bigr)}
{\sum_{u' \in \mathcal{N}(v)} \exp\!\bigl(e_{vu'}^{(k)}\bigr)}.
\end{aligned}
\label{eq:attn}
\end{equation}
The multi-head aggregation, layer normalization, and residual connection give:
\begin{equation}
\mathbf{h}_v^{(\ell)} = \mathbf{h}_v^{(\ell-1)} +
    \mathrm{ReLU}\!\left(\mathrm{LN}\!\left(
    \Big\|_{k=1}^{K_h}
    \sum_{u \in \mathcal{N}(v)} \alpha_{vu}^{(k)}\,
    \mathbf{W}^{(k)} \mathbf{h}_u^{(\ell-1)}
    \right)\right),
\label{eq:gatconv}
\end{equation}
where $\|$ denotes head concatenation, yielding
$\mathbf{h}_v^{(\ell)} \in \mathbb{R}^H$.
After $L$ layers each node carries a context-aware embedding
$\mathbf{h}_v^{(L)} \in \mathbb{R}^H$ encoding its own features
and those of its multi-hop neighbourhood.

\subsubsection{Cost Estimation Feature Vectors}
\label{sec:action_feats}
Node embeddings capture relational context, but each candidate
job--machine--reticle assignment also requires explicit timing and
batching information. For each candidate action \(a=(j,m,r)\),
we compute a 12-dimensional feature vector
\(\mathbf{f}_{j,m,r}\in\mathbb{R}^{12}\), shown in
Table~\ref{tab:action_features}, by simulating the action.

To compute this vector, we define two readiness quantities:
\(\widehat{A}_{m,r}\) is the earliest time machine \(m\) is ready to
process job \(j\) with reticle \(r\), accounting for any setup delay
from switching reticles; \(\widehat{B}_{r,m}\) is the earliest time
reticle \(r\) is ready at machine \(m\), accounting for any transfer
delay. The earliest feasible start and completion times are then
\begin{equation}
s^* = S_j(a\mid s_t)
=
\max\{a_j,\widehat{A}_{m,r},\widehat{B}_{r,m}\},
\qquad
e^* = s^* + p_j.
\label{eq:action_start_completion}
\end{equation}

Let
\begin{equation}
P_{\Sigma}=\sum_{i\in\mathcal{J}}p_i,\qquad
\bar{p}=J^{-1}\sum_{i\in\mathcal{J}}p_i
\label{eq:proc_time_norm}
\end{equation}
denote the total processing time and mean processing time, respectively.
The first seven features quantify immediate scheduling cost; the last
five quantify future batching opportunity.

\begin{table*}[!t]
\centering
\caption{Per-action feature vector $\mathbf{f}_{jmr} \in \mathbb{R}^{12}$.}
\label{tab:action_features}
\small
\setlength{\tabcolsep}{4pt}
\renewcommand{\arraystretch}{1.15}
\begin{tabular}{clp{0.68\textwidth}}
\toprule
\textbf{Idx} & \textbf{Name} & \textbf{Definition} \\
\midrule
\multicolumn{3}{l}{\emph{Myopic cost features}} \\
1  & makespan increase & $\max(0,\, e^* - C_{\max}(s_t))\,/\,P_{\Sigma}$ \\
2  & wait to start     & $(s^* - t)\,/\,\bar{p}$ \\
3  & job size          & $p_j\,/\,P_{\Sigma}$ \\
4  & setup ratio       & $t^{\mathrm{setup}}_{\psi_m r}\,/\,p_j$ \\
5  & transfer ratio    & $t^{\mathrm{trans}}_{\ell_r m}\,/\,p_j$ \\
6  & machine idle      & $(s^*-\widehat{A}_{m,r})\,/\,\bar{p}$ \\
7  & reticle idle      & $(s^*-\widehat{B}_{r,m})\,/\,\bar{p}$ \\
\midrule
\multicolumn{3}{l}{\emph{Future-batching features}} \\
8  & reticle demand share &
$|\{j' \in \mathcal{J}^{\mathrm{wait}}_t \setminus \{j\}:
\exists m'\in\mathcal{M},\ (m',r)\in\mathcal{Q}_{j'}\}|\,/\,J$ \\
9  & machine demand share &
$|\{j' \in \mathcal{J}^{\mathrm{wait}}_t \setminus \{j\}:
\exists r'\in\mathcal{R},\ (m,r')\in\mathcal{Q}_{j'}\}|\,/\,J$ \\
10 & pair demand share &
$|\{j' \in \mathcal{J}^{\mathrm{wait}}_t \setminus \{j\}:
(m,r)\in\mathcal{Q}_{j'}\}|\,/\,J$ \\
11 & extends batch        & $\mathbb{1}[r = \psi_m]$ \\
12 & reticle at machine   & $\mathbb{1}[\ell_r = m]$ \\
\bottomrule
\end{tabular}
\end{table*}

\subsubsection{Action Head}\label{sec:scoring}
Let $K = |\mathcal{A}(s_t)|$ denote the total number of candidate actions at step $t$. The action head processes all $K$ candidates simultaneously, producing a $K$-dimensional logit vector that is then normalized by softmax. For each action $a_k \in \mathcal{A}(s_t)$, we construct an input vector:
\begin{equation}
\mathbf{u}_k = \bigl[\mathbf{h}_j^{(L)} \;\|\; \mathbf{h}_m^{(L)} \;\|\; \mathbf{h}_r^{(L)} \;\|\; \mathbf{h}_g \;\|\; \mathbf{f}_{k}\bigr] \in \mathbb{R}^{4H+12},
\label{eq:action_input}
\end{equation}
where the node embeddings correspond to the job, machine, and reticle in the action, and $\mathbf{f}_{k} \in \mathbb{R}^{12}$ contains cost-estimate features. Each action vector is processed through a residual MLP:
\begin{align}
\mathbf{z}_k &= \mathbf{W}_{\mathrm{act}}\,\mathbf{u}_k, \notag \\
\mathbf{z}_k' &= \mathbf{z}_k + \mathbf{W}_2^{\mathrm{res}}\,\sigma\!\bigl(\mathbf{W}_1^{\mathrm{res}}\,\mathrm{LN}(\mathbf{z}_k)\bigr), \label{eq:action_score} \\
\mathrm{logit}_k &= \mathbf{w}^{\top} \sigma(\mathbf{z}_k'), \notag
\end{align}
where $\mathbf{W}_{\mathrm{act}} \in \mathbb{R}^{H \times (4H+12)}$.

The policy distribution is:
\begin{equation}
\pi_\theta(a_t \mid s_t) = \mathrm{softmax}\!\left([\mathrm{logit}_k]_{k=1}^K\right) \in \mathbb{R}^{K}.
\label{eq:softmax}
\end{equation}

\subsection{Training}\label{sec:reinforce}
One of the difficulties of RL for scheduling is step reward shaping. In makespan minimization, the objective value is only known at the end of the episode when all jobs are completed, making it challenging to design meaningful intermediate rewards that guide the policy toward good decisions. Therefore, we train the model with episodic reward, i.e., REINFORCE. The key challenge of REINFORCE is high variance~\cite{sutton2018reinforcement, lee2024attention} due to sparse episodic rewards. We design heuristic-anchored parallel episodic rollout to mitigate this by generating different trajectories that create diverse training experiences.
To reduce variance and generate diverse rollouts, POMO~\cite{kwon2020pomo} exploits permutation symmetry (e.g., alternative starting nodes in TSP) and Lee et al.~\cite{lee2024attention} leverage parallel sampling. The DRCLSP has no such symmetry, and independently sampled rollouts from the same stochastic policy on the same instance tend to collapse onto similar dispatching sequences as the policy is trained. We instead manufacture diversity by anchoring the first $S$ dispatch decisions of each rollout to a distinct heuristic rule; the learned policy takes over thereafter. We note that a controlled comparison against independently sampled rollouts is not included in this study; the variance-reduction rationale is a design motivation rather than an empirically isolated result.
We use 10 anchors, covering a broad spectrum of dispatching philosophies: FIFO (earliest arrival), SPT (shortest processing time), LPT (longest processing time), EDD (earliest due date), Slack (tightest deadline margin), CR (critical ratio), Random (uniform random selection), Batch (prefers jobs that extend the current reticle batch), MOPR (selects the reticle needed by the most waiting jobs), and RL (no forcing; the learned policy acts at step 1 as well).
For each problem instance, we generate one rollout per anchor to create diverse scheduling solutions. The model parameters are then updated following the REINFORCE gradient:
\begin{equation}
\nabla_\theta J(\pi_\theta)
\approx
\frac{1}{N}
\sum_{n=1}^{N}
\sum_{t=S+1}^{T}
\nabla_\theta
\ln\pi_\theta(a_t\mid s_t)\,
\bigl(R(\tau_n)-b\bigr),
\label{eq:reinforce_simple}
\end{equation}
where $R(\tau_n)$ is the Monte-Carlo episodic reward of trajectory $n$, $b = \frac{1}{N}\sum_{n=1}^N R(\tau_n)$ is the average episodic reward, and the sum starts from $S+1$ to exclude forced anchor steps. Algorithm~\ref{alg:ha_rollout} summarizes the overall training procedure.

\begin{algorithm}[t]
\caption{Heuristic-Anchored Parallel Episodic Rollout Training}
\label{alg:ha_rollout}
\begin{algorithmic}[1]
\State \textbf{Input:} anchor heuristics $\mathcal{H} = \{h_1,\dots,h_N\}$ ($N=10$), anchor steps $S$, learning rate $\eta$
\State Initialize policy parameters $\theta$
\For{each training epoch}
    \State Sample a problem instance from the size-mix pool
    \For{each anchor $h_n \in \mathcal{H}$ \textbf{in parallel}}
        \State Initialize state $s_0$ from the instance
        \For{$t = 0$ to $S-1$}
            \State $a_t \gets h_n(s_t)$ \Comment{dispatch by anchor heuristic}
            \State $s_{t+1} \gets \text{Transition}(s_t, a_t)$
        \EndFor
        \For{$t = S$ to $T-1$}
            \State $a_t \sim \pi_\theta(a_t \mid s_t)$ \Comment{learned policy takes over}
            \State $s_{t+1} \gets \text{Transition}(s_t, a_t)$
        \EndFor
        \State $R(\tau_n) \gets -C_{\max}(s_T) - c_{\mathrm{skip}} \cdot |\{t < T : a_t = \mathrm{SKIP}\}|$
    \EndFor
    \State $b \gets \frac{1}{N}\sum_{n=1}^N R(\tau_n)$
    \State $g \gets \frac{1}{N}\sum_{n=1}^N \sum_{t=S+1}^{T} \nabla_\theta \ln \pi_\theta(a_t \mid s_t)\,(R(\tau_n) - b)$
    \State $\theta \gets \theta + \eta \, g$
\EndFor
\end{algorithmic}
\end{algorithm}

To promote generalization across problem scales, in each epoch a problem
is drawn uniformly at random from a pool of six size-mix combinations:
$J \in \{20, 50\}$ jobs $\times$ \{low, medium, high\} reticle
mix. The proposed model can process variable-size graphs natively since weights are
shared across node counts, requiring no architectural changes between
problem sizes. Instances larger than 50 jobs are encountered only at
test time and are therefore strictly out-of-distribution in both size
and machine/reticle counts.

\subsection{Inference}
\label{sec:inference}

At test time the trained policy can be deployed in two modes: a fast
greedy decoder, and a slower rollout decoder that trades computation
for solution quality.

\subsubsection{Greedy Decoding}
\label{sec:greedy}

The greedy decoder selects the highest-scoring action $a_t^*$ at each step $t$.
\begin{equation}
a_t^* = \arg\max_{a \in \mathcal{A}(s_t)} \pi_\theta(a \mid s_t).
\label{eq:greedy}
\end{equation}

\subsubsection{Rollout Decoding}\label{sec:rollout}
To improve solution quality at the cost of additional computation,
we integrate the Bertsekas rollout algorithm~\cite{bertsekas1999rollout}. It leverages the trained greedy policy as a base heuristic and performs
one-step lookahead to re-score each candidate action.
We also propose an additional variant, the $(\alpha,\beta,\gamma)$-rollout,
that balances solution quality and computational cost via three
parameters: $\alpha$ restricts the candidate actions at each step
to the top-$\alpha$ actions ranked by the greedy policy score,
$\beta$ is the beam width specifying the number of partial schedules
carried forward at each step, and $\gamma$ is the truncation horizon
defining the number of leading dispatch steps over which beam-rollout
is applied; beyond step $\gamma$ all surviving beams are completed
by pure greedy decoding under $\pi_\theta$.

Formally, at each step $t \leq \gamma$, each of the $\beta$ active
beams expands over its top-$\alpha$ candidate triples, commits to
each candidate, and completes the remaining schedule greedily to
obtain a lookahead makespan estimate. The $\beta$ expansions with
the lowest estimated makespan are retained:
\begin{equation}
\begin{aligned}
\mathcal{B}_{t+1}
=&\;
\underset{|\mathcal{B}|=\beta}{\arg\min}
\Bigl\{
\hat{C}_{\max}(s_t^{(b)},j,m,r):
\\
&
b\in\mathcal{B}_t,\;
(j,m,r)\in
\mathcal{A}^{\alpha}(s_t^{(b)})
\Bigr\},
\qquad t\le\gamma.
\end{aligned}
\label{eq:rollout}
\end{equation}
After step $\gamma$, the beam with the lowest makespan is selected
and completed greedily. This $(\alpha,\beta,\gamma)$-rollout decoder
trades inference speed for solution quality.

\section{Computational Results}
\label{sec:results}

\subsection{Experimental Setup}

All experiments are conducted on a machine equipped with an
NVIDIA GeForce RTX 5080 GPU (16\,GB) and an AMD Ryzen 9 9900X
12-core CPU (32\,GB), running Windows 11. The proposed model is
implemented in Python 3.12 with PyTorch and CUDA 12.8. The CP
baseline uses OR-Tools 9.15. Training requires approximately 5 hours
for 300 epochs.

Training instances are generated following Ham~\cite{ham2018scheduling}.
The sequence-dependent setup times $t^{\mathrm{setup}}_{rr'}$ and
location-dependent transfer times $t^{\mathrm{trans}}_{mm'}$ follow
$U(1,5)$ and $U(20,40)$ minutes, respectively. Processing times
$p_j \sim U(10,25)$ minutes. Half of the jobs are available at time 0;
the remainder arrive during the planning horizon.
Table~\ref{tab:instances} summarizes the instance configurations.

Instances are partitioned into three disjoint sets: a training set
(20/50, generated online from the same distribution),
a validation set (50 fixed 20-job medium-mix instances, evaluated
every 10 epochs under greedy decoding for model selection), and a
test set of 10 independent benchmark replications per configuration
(120 instances total). The 100/200-job configurations are never seen
during training and serve as the primary out-of-distribution
generalization benchmark.

\begin{table}[h]
\centering
\caption{Instance configurations. Training instances are generated
online; test instances follow Ham~\cite{ham2018scheduling}.}
\label{tab:instances}
\begin{tabular}{llccc}
\toprule
\textbf{Size} & \textbf{Mix} & \textbf{Jobs} & \textbf{Machines} & \textbf{Reticles} \\
\midrule
\multirow{3}{*}{Small (train/test)}    & Low    & 20 & 3 & 5   \\
                                       & Medium & 20 & 3 & 10  \\
                                       & High   & 20 & 3 & 20  \\
\midrule
\multirow{3}{*}{Medium (train/test)}   & Low    & 50 & 5 & 10  \\
                                       & Medium & 50 & 5 & 20  \\
                                       & High   & 50 & 5 & 40  \\
\midrule
\multirow{3}{*}{Large (test only)}    & Low    & 100 & 15 & 30 \\
                                       & Medium & 100 & 15 & 60 \\
                                       & High   & 100 & 15 & 90 \\
\midrule
\multirow{3}{*}{Industry (test only)}  & Low    & 200 & 30 & 50  \\
                                       & Medium & 200 & 30 & 100 \\
                                       & High   & 200 & 30 & 200 \\
\bottomrule
\end{tabular}
\end{table}

\subsubsection{Baseline Methods}
Previous studies have shown that constraint programming (CP) generally outperforms mixed-integer programming (MIP) for lithography scheduling problems~\cite{ham2018scheduling, cp_litho_rolling}. Furthermore, practical lithography scheduling environments require high-quality schedules to be generated within strict computational time limits. Following industrial practice, we use CP, implemented with OR-Tools, as the optimization baseline and impose a 120\,s time limit per instance~\cite{ham2018scheduling}.

In addition to CP, we evaluate three classical dispatching heuristics as baselines: FIFO (First In First Out, dispatches by earliest arrival time), SPT (Shortest Processing Time), and LPT (Longest Processing Time). These rules dispatch greedily at every decision epoch without any learned component, selecting from the feasible action set based solely on job attributes.

Performance is evaluated by comparing the makespan obtained by each method with that obtained by CP. The primary metric is the relative performance gap with respect to CP:
\begin{equation}
\mathrm{Gap}(\%) =
\frac{C_{\mathrm{method}} - C_{\mathrm{CP}}}
{C_{\mathrm{CP}}}
\times 100,
\label{eq:gap_metric}
\end{equation}
where $C_{\mathrm{method}}$ and $C_{\mathrm{CP}}$ denote the makespans produced by the evaluated method and CP, respectively.

\subsubsection{Model Configuration}\label{sec:model_config}
We select the final model configuration through a one-factor-at-a-time
search over five hyper-parameters: GNN depth $L \in \{2, 3, 4\}$,
hidden dimension $H \in \{64, 128, 256\}$, batch size
$B \in \{8, 16, 32\}$, anchor steps $S \in \{2, 3, 5\}$, and entropy
coefficient $\lambda_{\mathrm{ent}} \in \{0.01, 0.05, 0.10\}$, for a
total of 11 configurations evaluated over 300 training
epochs. Each candidate is assessed by mean makespan on the validation
set under greedy decoding.

GNN depth, hidden dimension, and batch size show negligible sensitivity
across all tested values. Increasing anchor steps beyond $S{=}2$ is
consistently harmful, as longer heuristic forcing prevents the policy
from correcting early dispatching conflicts. The entropy coefficient
has the largest impact; $\lambda_{\mathrm{ent}}{=}0.01$ achieves the
lowest validation makespan and is adopted. The final configuration is
summarized in Table~\ref{tab:hyperparams}.

\begin{table}[h]
\centering
\caption{Selected model \& training hyper-parameters.}
\label{tab:hyperparams}
\begin{tabular}{lc}
\toprule
\textbf{Hyperparameter} & \textbf{Value} \\
\midrule
GNN depth $L$                 & 3 \\
Hidden dimension $H$         & 128 \\
Attention heads $K_h$        & 4 \\
Anchor rules                 & 10 \\
Anchor steps $S$             & 2 \\
Batch size $B$       & 16 \\
Entropy coefficient $\lambda_{\mathrm{ent}}$ & 0.01 \\
Learning rate                & $3 \times 10^{-4}$ \\
\bottomrule
\end{tabular}
\end{table}

\subsection{Computational Results}\label{sec:generalization}

Tables~\ref{tab:results_small}--\ref{tab:results_industry} report performance of all methods compared to CP across all 12 test configurations. All RL results use the pruned graph with active reticles $\mathcal{R}^{\mathrm{active}}_t$. \emph{Anchor RL} denotes the best result from 10 heuristic-anchored greedy rollouts. \emph{RL-Rollout} applies the original Bertsekas rollout~\cite{bertsekas1999rollout} using the trained policy as the base heuristic. \emph{RL-($\alpha$,$\beta$,$\gamma$)-Rollout} refers to the $(\alpha,\beta,\gamma)$-rollout decoders from Section~\ref{sec:rollout}. For all rollout experiments, we use $\alpha = 30$ (considering the top 30 actions from the trained policy) and $\beta = 3$ (beam width). We use $\gamma = \text{full}$ for small and medium instances, $\gamma = 10$ for large instances, and $\gamma = 2$ for industrial-size instances to ensure fair comparison within the 120-second time budget.

Gap is computed by~\eqref{eq:gap_metric}; negative values indicate the method outperforms CP within its time budget. \#Opt shows the number of instances (out of 10) where CP proved optimality within the time limit.

\begin{table}[t]
\centering
\caption{Small-size results (20-job, 3-machine), 10 instances/mix,
mean gap (\%) vs.\ CP. $\pm$ denotes the standard deviation of the
per-instance gap over the 10 instances.}
\label{tab:results_small}
\begin{adjustbox}{max width=\columnwidth}

\footnotesize
\setlength{\tabcolsep}{4pt}

\begin{tabular}{l c ccc cccc}
\toprule
\multirow{2}{*}{\textbf{Mix}} &
\multirow{2}{*}{\textbf{\#Opt}} &
\multicolumn{3}{c}{\textbf{Dispatching Heuristics}} &
\multicolumn{4}{c}{\textbf{RL-based}} \\
\cmidrule(lr){3-5}
\cmidrule(lr){6-9}
&
&
\textbf{FIFO} & \textbf{SPT} & \textbf{LPT} & \textbf{RL} & \textbf{Anchor} & \textbf{Rollout} & \textbf{RL-$(\alpha,\beta,\gamma)$} \\
\midrule
Low    & 10/10 & $+46.1$ & $+58.5$ & $+48.1$ & $+13.7$ & $+11.3$ & $+6.0$ & $+4.8 \pm 3.0$ \\
Medium & 9/10  & $+39.9$ & $+41.0$ & $+39.1$ & $+15.6$ & $+9.1$  & $+4.3$ & $+3.1 \pm 2.2$ \\
High   & 7/10  & $+37.9$ & $+36.3$ & $+33.4$ & $+7.2$  & $+5.6$  & $+3.1$ & $+2.2 \pm 1.9$ \\
\bottomrule
\end{tabular}
\end{adjustbox}
\end{table}

\begin{table}[t]
\centering
\caption{Medium-size results (50-job, 5-machine), 10 instances/mix,
mean gap (\%) vs.\ CP (120\,s limit). $\pm$ denotes the standard
deviation of the per-instance gap over the 10 instances.}
\label{tab:results_medium}
\begin{adjustbox}{max width=\columnwidth}

\footnotesize
\setlength{\tabcolsep}{4pt}

\begin{tabular}{l c ccc cccc}
\toprule
\multirow{2}{*}{\textbf{Mix}} &
\multirow{2}{*}{\textbf{\#Opt}} &
\multicolumn{3}{c}{\textbf{Dispatching Heuristics}} &
\multicolumn{4}{c}{\textbf{RL-based}} \\
\cmidrule(lr){3-5}
\cmidrule(lr){6-9}
&
&
\textbf{FIFO} & \textbf{SPT} & \textbf{LPT} & \textbf{RL} & \textbf{Anchor} & \textbf{Rollout} & \textbf{RL-$(\alpha,\beta,\gamma)$} \\
\midrule
Low    & 1/10 & $+50.2$ & $+53.7$ & $+55.0$ & $+11.0$ & $+7.7$ & $+2.7$ & $+2.5 \pm 2.1$ \\
Medium & 1/10 & $+41.4$ & $+43.1$ & $+40.3$ & $+8.4$  & $+5.6$ & $+1.5$ & $+1.0 \pm 0.9$ \\
High   & 3/10 & $+34.5$ & $+34.5$ & $+35.1$ & $+8.3$  & $+5.2$ & $+2.0$ & $+1.7 \pm 1.2$ \\
\bottomrule
\end{tabular}
\end{adjustbox}
\end{table}

\begin{table}[h]
\centering
\caption{Large-size results (100-job, 15-machine), 10 instances/mix,
mean gap (\%) vs.\ CP (120\,s limit, timeout on all instances).
RL-($\alpha,\beta,\gamma$)-Rollout uses $\gamma=10$;
$*$ = fails to complete within the 120\,s budget at this problem size.
$\pm$ denotes the standard deviation of the per-instance gap over the
10 instances.}
\label{tab:results_large}
\begin{adjustbox}{max width=\columnwidth}

\footnotesize
\setlength{\tabcolsep}{4pt}

\begin{tabular}{l c ccc cccc}
\toprule
\multirow{2}{*}{\textbf{Mix}} &
\multirow{2}{*}{\textbf{\#Opt}} &
\multicolumn{3}{c}{\textbf{Dispatching Heuristics}} &
\multicolumn{4}{c}{\textbf{RL-based}} \\
\cmidrule(lr){3-5}
\cmidrule(lr){6-9}
&
&
\textbf{FIFO} & \textbf{SPT} & \textbf{LPT} & \textbf{RL} & \textbf{Anchor} & \textbf{Rollout} & \textbf{RL-$(\alpha,\beta,\gamma)$} \\
\midrule
Low    & 0/10 & $+39.4$ & $+41.7$ & $+41.6$ & $+4.9$ & $-2.0$ & $*$ & $-4.6 \pm 2.2$ \\
Medium & 0/10 & $+40.8$ & $+42.8$ & $+42.4$ & $+7.0$ & $+3.0$ & $*$ & $+0.2 \pm 1.3$ \\
High   & 0/10 & $+38.7$ & $+42.9$ & $+38.2$ & $+6.6$ & $+4.0$ & $*$ & $+1.1 \pm 1.3$ \\
\bottomrule
\end{tabular}
\end{adjustbox}
\end{table}

The results demonstrate strong performance of the RL-based approaches across all problem sizes, with clear improvements as decoder sophistication increases. On small instances (20-job), where CP can solve most problems to optimality, the RL methods achieve competitive performance with the RL-($\alpha,\beta,\gamma$)-Rollout decoder reaching within 2.2--4.8\% of CP. The greedy RL policy alone reduces the gap from 33--58\% (classical heuristics) to 7--16\%, while the anchor approach provides further improvement to 5--11\%.

As problem size increases to medium instances (50-job), CP's ability to prove optimality diminishes significantly (only 1--3 instances out of 10), yet the RL methods maintain consistent performance. The RL-($\alpha,\beta,\gamma$)-Rollout decoder achieves gaps of only 1.0--2.5\%, substantially outperforming classical dispatching rules that show 34--55\% gaps.

The largest gains occur on large instances (100-job) where CP times out on all instances. Here, the RL methods begin to outperform CP's best-found solutions within the time limit, with RL-($\alpha,\beta,\gamma$)-Rollout achieving a negative gap of $-4.6\%$ on low-mix instances. Note that the RL-Rollout decoder exceeds the time limit at this scale. This suggests the RL policy has learned effective dispatching strategies that CP cannot discover within reasonable time bounds.

The industry-size results (200-job, 30-machine) represent a significant generalization challenge, as these instances are $4\times$ larger in job count than the largest training instances (200 vs.\ 50 jobs, 30 vs.\ 5 machines) and use machine/reticle configurations never seen during training. Despite this, the RL methods generalize effectively. The greedy policy achieves negative gaps on low-mix instances ($-10.2\%$) and remains competitive on medium/high-mix configurations. The RL-($\alpha,\beta,\gamma$)-Rollout decoder consistently outperforms CP across all mixes, achieving up to $-16.0\%$ improvement on low-mix instances. Standard deviations of 2.3--3.3 points at $N{=}200$ indicate that this improvement over CP is consistent across all 10 instances of each mix. Classical heuristics show relatively better performance on these large instances (18--32\% gaps vs.\ 33--58\% on smaller problems), indicating that classical heuristics scale relatively better at this size, though the RL methods retain a substantial overall advantage.

\begin{table}[h]
\centering
\caption{Industry-size results (200-job, 30-machine), 10 instances/mix,
mean gap (\%) vs.\ CP (120\,s limit, timeout on all instances).
RL-($\alpha,\beta,\gamma$)-Rollout uses $\gamma=2$.
Out-of-distribution: never seen during training.
$*$ = fails to complete within the 120\,s budget at this problem size.
$\pm$ denotes the standard deviation of the per-instance gap over the
10 instances.}
\label{tab:results_industry}
\begin{adjustbox}{max width=\columnwidth}

\footnotesize
\setlength{\tabcolsep}{4pt}

\begin{tabular}{l c ccc cccc}
\toprule
\multirow{2}{*}{\textbf{Mix}} &
\multirow{2}{*}{\textbf{\#Opt}} &
\multicolumn{3}{c}{\textbf{Dispatching Heuristics}} &
\multicolumn{4}{c}{\textbf{RL-based}} \\
\cmidrule(lr){3-5}
\cmidrule(lr){6-9}
&
&
\textbf{FIFO} & \textbf{SPT} & \textbf{LPT} & \textbf{RL} & \textbf{Anchor} & \textbf{Rollout} & \textbf{RL-$(\alpha,\beta,\gamma)$} \\
\midrule
Low    & 0/10 & $+21.2$ & $+22.8$ & $+18.3$ & $-10.2$ & $-13.8$ & $*$ & $-16.0 \pm 2.3$ \\
Medium & 0/10 & $+29.9$ & $+32.4$ & $+29.7$ & $-3.3$  & $-6.9$  & $*$ & $-9.7 \pm 3.3$  \\
High   & 0/10 & $+29.6$ & $+31.9$ & $+30.2$ & $+0.8$  & $-1.7$  & $*$ & $-3.3 \pm 2.6$  \\
\bottomrule
\end{tabular}
\end{adjustbox}
\end{table}

Table~\ref{tab:speed} reports mean wall-clock inference time per
instance. RL inference time grows from $0.04$\,s at $N{=}20$ to
$1.8$\,s at $N{=}200$, remaining below 2\,s even at industrial scale
and yielding speedups of $875\times$--$68\times$ over CP. Anchor RL evaluates the 10
heuristic-anchored rollouts in parallel, incurring modest overhead
over RL alone. The RL-Rollout decoder incurs
higher cost reaching $21.2$\,s at
$N{=}50$ and fails to complete within the 120\,s time budget for
larger instances, while RL-($\alpha,\beta,\gamma$)-Rollout with
$\gamma=10$ completes in $118.8$\,s at $N{=}100$. For industrial-size
instances, RL-($\alpha,\beta,\gamma$)-Rollout with $\gamma{=}2$
completes in $116.4$\,s, remaining the only decoder to
surpass CP by a double-digit margin (200-job low-mix, $-16.0\%$).

\begin{table}[h]
\centering
\caption{Mean wall-clock inference time per instance.
TO = CP timeout at 120\,s; $*$ = fails to complete within the 120\,s
time budget at this problem size; -- = not applicable at this problem size.}
\label{tab:speed}
\begin{adjustbox}{max width=\columnwidth}
\begin{tabular}{lcccc}
\toprule
\textbf{Method} & \textbf{20-job} & \textbf{50-job} &
\textbf{100-job} & \textbf{200-job} \\
\midrule
CP
    & 33.2\,s & 105.1\,s & 120.6\,s (TO) & 121.5\,s (TO) \\
RL
    & 0.04\,s & 0.08\,s  & 0.32\,s       & 1.8\,s        \\
Anchor RL
    & 0.11\,s & 0.23\,s  & 1.2\,s       & 3.4\,s        \\
RL-Rollout
    & 2.4\,s  & 21.2\,s  & $*$      & $*$            \\
RL-($\alpha,\beta,\gamma$)-Rollout ($\gamma{=}\mathrm{full}$)
    & 4.8\,s  & 60.5\,s  & $*$      & $*$   \\
RL-($\alpha,\beta,\gamma$)-Rollout ($\gamma{=}10$)
    & --   & --   & 118.8\,s    & --   \\
RL-($\alpha,\beta,\gamma$)-Rollout ($\gamma{=}2$)
    & --   & --   & --     & 116.4\,s   \\
\midrule
Speedup (RL vs.\ CP)
    & $875\times$ & $1252\times$ & $380\times$ & $68\times$ \\
\bottomrule
\end{tabular}
\end{adjustbox}
\end{table}

\subsection{Ablation Study: Effect of Reticle-Edge Pruning}
\label{sec:ablation_pruning}

We isolate the contribution of reticle-edge pruning
(Section~\ref{sec:edge_pruning}) by comparing the RL policy with and
without pruning at $N{=}200$, where the unpruned reticle--reticle block
contains $R(R-1){=}39{,}800$ edges for the high-mix configuration. The
comparison uses the same trained weights in both conditions, so any
difference is attributable to graph construction alone. Because these
weights were learned under the pruned representation, the experiment
measures the effect of graph construction at inference for the trained
policy; it does not compare two policies trained independently with and
without pruning.

\begin{figure}[t]
\centering
\includegraphics[width=0.9\columnwidth]{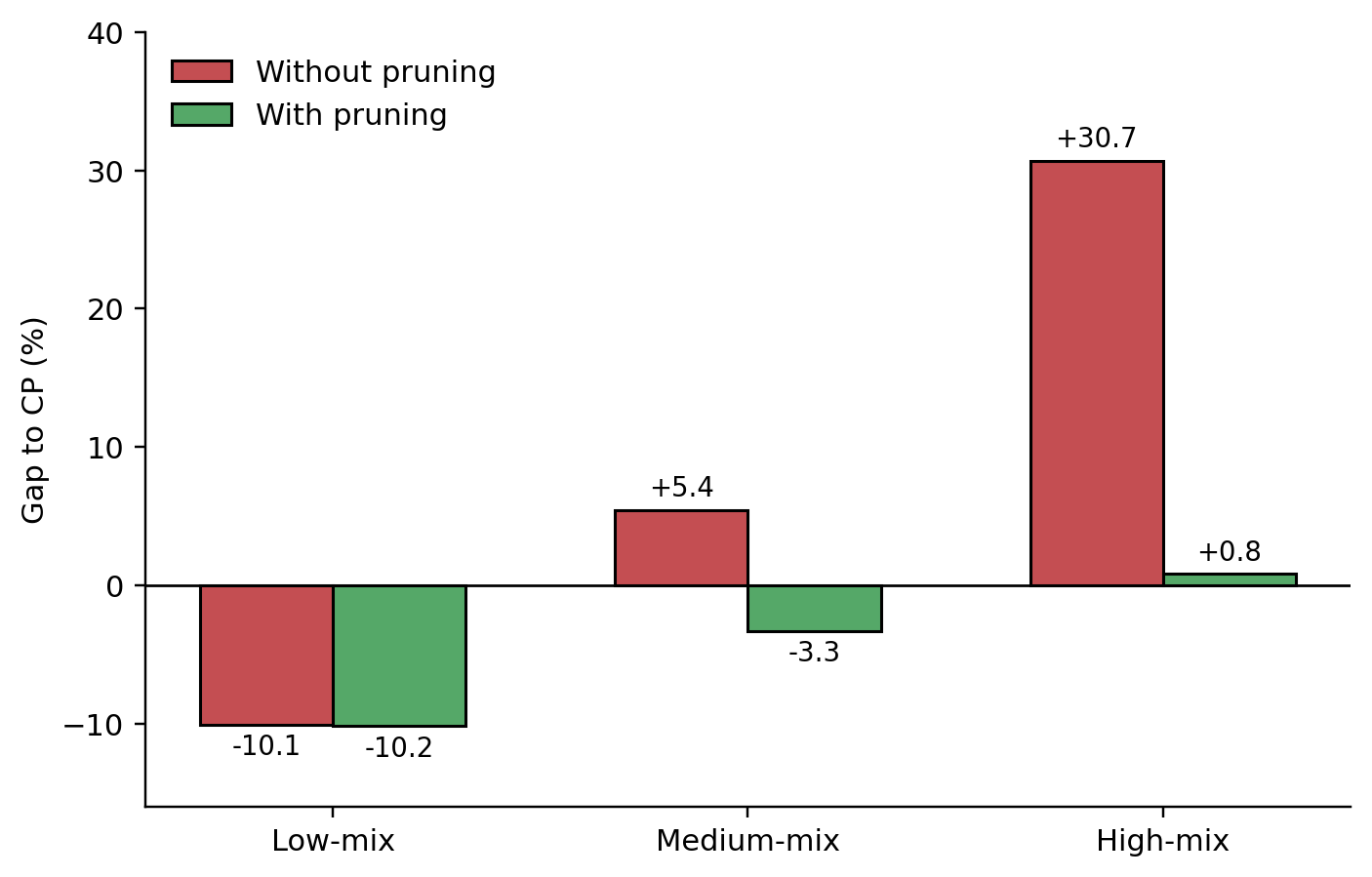}
\caption{Gap to CP (\%) at $N{=}200$, with and without reticle-edge
pruning, across the three reticle mix levels. Pruning has almost no
effect on low-mix instances, converts a positive gap to a negative
one on medium-mix, and produces the decisive swing on high-mix
(+30.7\% to +0.8\%).}
\label{fig:ablation_pruning}
\end{figure}

The effect is strongly mix-dependent, as shown in Figure~\ref{fig:ablation_pruning}. On low-mix instances, where the
reticle inventory is small relative to the job set and nearly every
reticle is active at any decision epoch, pruning removes almost no
edges and the result is essentially unchanged: the mean gap to CP moves
from $-10.1\%$ to $-10.2\%$. On medium-mix instances, pruning converts a
positive gap into a negative one, from $+5.4\%$ to $-3.3\%$. The
decisive case is high-mix, where the inventory reaches 200 reticles and
the great majority of them are irrelevant to any pending decision:
pruning reduces the mean gap from $+30.7\%$ to $+0.8\%$, a swing of
approximately 30 percentage points. Without pruning, the policy at this
scale is on par with the classical dispatching heuristics of
Table~\ref{tab:results_industry} ($+30.7\%$ vs.\ their
$+29.6$--$+31.9\%$); with pruning, it is competitive with CP. This single architectural change, applied without retraining,
therefore accounts for most of the performance difference at industrial
scale and is consistent with the interpretation that the dense
reticle--reticle block dilutes the attention signal rather than
informing it.

\section{Conclusion}
\label{sec:conclusion}

This paper presented a graph reinforcement learning framework for
dual-resource constrained lithography scheduling, a problem central
to semiconductor fab throughput that has received limited attention
from the RL community. The central claim of this work is that
\emph{problem-aware graph design}, and specifically what the scheduling
graph deliberately omits, is what makes a learned dispatching policy
usable at industrial scale. That claim is realized through four
contributions: reticle-edge pruning, which reduces the dominant
$O(R^2)$ reticle--reticle edge block to only the contention signals
relevant to pending decisions; heuristic-anchored parallel episodic
rollout, a training methodology that manufactures rollout diversity by
seeding each episode from a distinct dispatching heuristic, designed to
avoid the trajectory collapse that standard POMO suffers on problems
without permutation symmetry; a truncated $(\alpha,\beta,\gamma)$-rollout
decoder that converts additional wall-clock time into solution quality
within a fixed budget; and multi-size training that yields a single
policy transferable to instances far larger than any seen during
training. All four operate over a heterogeneous Graph Attention Network
that represents jobs, machines, and reticles as interacting entities.

Experiments on Ham's benchmark suite demonstrate that the RL
policy approaches CP solution quality on small instances, with
greedy decoding delivering sub-100\,ms inference on small and medium
instances and sub-2\,s inference even at industrial scale (200 jobs),
and rollout decoding improving solution quality at additional
computation within the 120\,s budget. At
industrial scale ($N=200$, out-of-distribution), where CP exhausts
its 120\,s budget without proving optimality, the RL policy with
reticle-edge pruning, augmented with anchor or rollout decoding,
surpasses CP on all three mix levels. The
RL-($\alpha,\beta,\gamma$)-Rollout decoder further widens this gap, achieving up to
$16.0\%$ improvement over CP on 200-job instances. The ablation of
Section~\ref{sec:ablation_pruning} isolates the effect most sharply:
on 200-job high-mix instances, pruning alone moves the policy from
$+30.7\%$ to $+0.8\%$ relative to CP with no retraining and no change
to the learned weights. A single decision about which edges to build
therefore accounts for most of the performance difference at this
scale, underscoring the importance of problem-aware graph design
for GNN-based scheduling policies.

Two limitations bound these results. First, the evaluation is static:
all jobs, machines, and reticles are known at the start of the planning
horizon, whereas production fabs face arrivals and disruptions during
execution. Second, CP is given a fixed 120\,s budget, so the reported
negative gaps state that the policy beats CP \emph{within that budget},
not that it beats the optimum. Future work includes extending the
framework to dynamic scheduling settings with real-time job arrivals
and machine breakdowns, integrating material handling system
constraints as modeled in practice, and exploring multi-objective
extensions that balance makespan against customer delivery
commitments.

\appendix

\numberwithin{equation}{section}
\renewcommand{\theequation}{\Alph{section}.\arabic{equation}}

\section{State Feature Definitions}
\label{app:features}

This appendix provides the complete definitions of the job, machine,
reticle, and global context feature vectors introduced in
Section~\ref{sec:mdp}.

\begin{table}[H]
\centering
\caption{Job node features $\mathbf{x}_j^{\mathrm{job}} \in \mathbb{R}^{8}$.}
\label{tab:job_features}
\begin{adjustbox}{max width=\columnwidth}
\begin{tabular}{clp{4.5cm}}
\toprule
\textbf{Index} & \textbf{Feature} & \textbf{Description} \\
\midrule
1 & status & $0.0$ = not arrived, $0.25$ = waiting, $0.5$ = processing, $1.0$ = finished \\
2 & processing time & $p_j$ \\
3 & arrival time & $a_j$ \\
4 & qualification count & $|\mathcal{Q}_j|$, number of feasible (machine, reticle) pairs \\
5 & start time & start time if processing, else $0$ \\
6 & end time & end time if processing, else $0$ \\
7 & assigned machine & index of assigned machine; $-1$ if unassigned \\
8 & assigned reticle & index of assigned reticle; $-1$ if unassigned \\
\bottomrule
\end{tabular}
\end{adjustbox}
\end{table}

\begin{table}[H]
\centering
\caption{Machine node features $\mathbf{x}_m^{\mathrm{mach}} \in \mathbb{R}^{8}$.}
\label{tab:machine_features}
\begin{adjustbox}{max width=\columnwidth}
\begin{tabular}{clp{4.5cm}}
\toprule
\textbf{Index} & \textbf{Feature} & \textbf{Description} \\
\midrule
1 & available time & time at which machine becomes free \\
2 & current load & number of jobs assigned or queued \\
3 & last reticle & index of last reticle used; $-1$ if none \\
4 & is busy & $1$ if currently processing, else $0$ \\
5 & utilization & fraction of elapsed time the machine has been busy \\
6 & waiting qualified & count of waiting jobs qualified for this machine \\
7 & unique reticles qualified & count of distinct reticles needed by waiting jobs on this machine \\
8 & extend demand & count of waiting jobs that extend the current reticle batch \\
\bottomrule
\end{tabular}
\end{adjustbox}
\end{table}

\begin{table}[H]
\centering
\caption{Reticle node features $\mathbf{x}_r^{\mathrm{ret}} \in \mathbb{R}^{8}$.}
\label{tab:reticle_features}
\begin{adjustbox}{max width=\columnwidth}
\begin{tabular}{clp{4.5cm}}
\toprule
\textbf{Index} & \textbf{Feature} & \textbf{Description} \\
\midrule
1 & location & index of machine where reticle currently resides \\
2 & available time & time at which reticle becomes free \\
3 & usage count & number of jobs that have used this reticle \\
4 & is busy & $1$ if currently in use, else $0$ \\
5 & waiting qualified & count of waiting jobs qualified for this reticle \\
6 & unique machines qualified & count of machines that waiting jobs can use with this reticle \\
7 & pair-at-location demand & count of waiting jobs that can use this reticle at its current machine \\
8 & is placed & $1$ if reticle is currently on some machine, else $0$ \\
\bottomrule
\end{tabular}
\end{adjustbox}
\end{table}

\begin{table}[H]
\centering
\caption{Global context vector $\mathbf{g}_t \in \mathbb{R}^{7}$.}
\label{tab:global_features}
\begin{adjustbox}{max width=\columnwidth}
\begin{tabular}{clp{4.5cm}}
\toprule
\textbf{Index} & \textbf{Feature} & \textbf{Description} \\
\midrule
1 & current time & current clock time \\
2 & jobs not arrived & fraction of jobs not yet arrived \\
3 & jobs waiting & fraction of jobs waiting for dispatch \\
4 & jobs processing & fraction of jobs currently in service \\
5 & jobs finished & fraction of jobs already completed \\
6 & current makespan & partial makespan of the schedule constructed so far, $C_{\max}(s_t) = \max_{j \text{ finished by } t} C_j$ \\
7 & feasible actions & $|\mathcal{A}(s_t)| / |\mathcal{A}|_{\max}$, where $|\mathcal{A}|_{\max}$ is the largest action-set size observed across the training instance pool for the current problem size \\
\bottomrule
\end{tabular}
\end{adjustbox}
\end{table}

\section{Test Instance Data}
\label{app:instances}

All 120 test instances are provided as supplementary JSON files
for reproducibility. Each file contains the complete problem
specification:

\begin{itemize}
\item \texttt{num\_jobs}, \texttt{num\_machines}, \texttt{num\_reticles}:
problem dimensions.

\item \texttt{jobs}: array of $J$ objects, each with
\texttt{processing\_time} ($p_j$), \texttt{arrival\_time} ($a_j$),
\texttt{due\_date} ($d_j$), and \texttt{qualified\_pairs}
(list of $[m,r]$ pairs $\in \mathcal{Q}_j$).

\item \texttt{transfer\_time}: $M \times M$ matrix of reticle transfer
times $t^{\mathrm{trans}}_{mm'}$.

\item \texttt{setup\_time}: $R \times R$ matrix of reticle setup times
$t^{\mathrm{setup}}_{rr'}$.

\item \texttt{initial\_reticle\_location}: mapping $\theta_r \to m$
for each reticle.

\item \texttt{last\_reticle\_used}: mapping $\varphi_m \to r$
for each machine.
\end{itemize}

Instances are named \texttt{\{size\}\_\{mix\}\_\{id\}.json}, e.g.,
\texttt{100job\_mediummix\_003.json}. All instance files, trained model
checkpoints, and evaluation code are publicly available at
\url{https://github.com/jlee-105/LithoOptimization}.

\section*{Acknowledgment}
During the preparation of this manuscript, the authors used an AI-based writing assistant for grammar and language checking and to assist in formatting result tables. All outputs were reviewed and verified by the authors, and all ideas, analyses, and conclusions are the product and responsibility of the authors.

\section*{Notices \& Disclaimers}
This work was conducted independently and does not use any Intel 
proprietary data, confidential information, or internal systems. 
The views expressed are those of the authors and do not necessarily 
represent the views of Intel Corporation.

\bibliographystyle{IEEEtran}
\bibliography{references_old}

@inproceedings{kwon2020pomo,
  title     = {{POMO}: Policy Optimization with Multiple Optima for Reinforcement Learning},
  author    = {Kwon, Yeong-Dae and Choo, Jinho and Kim, Byoungjip and Yoon, Iljoo and Gwon, Youngjune and Min, Seungjai},
  booktitle = {Advances in Neural Information Processing Systems},
  volume    = {33},
  pages     = {21188--21198},
  year      = {2020}
}

@misc{kool2018attention,
  title     = {Attention, Learn to Solve Routing Problems!},
  author={Wouter Kool and Herke van Hoof and Max Welling},
  year={2019},
  eprint={1803.08475},
  archivePrefix={arXiv},
  primaryClass={stat.ML},
  url={https://arxiv.org/abs/1803.08475}, 
}

@inproceedings{vinyals2015pointer,
  title     = {Pointer Networks},
  author    = {Vinyals, Oriol and Fortunato, Meire and Jaitly, Navdeep},
  booktitle = {Advances in Neural Information Processing Systems},
  volume    = {28},
  year      = {2015}
}

@misc{park2021schedulenet,
  title={ScheduleNet: Learn to solve multi-agent scheduling problems with reinforcement learning}, 
  author={Junyoung Park and Sanjar Bakhtiyar and Jinkyoo Park},
  year={2021},
  eprint={2106.03051},
  archivePrefix={arXiv},
  primaryClass={cs.LG},
  url={https://arxiv.org/abs/2106.03051}, 
}

@book{sutton2018reinforcement,
  title     = {Reinforcement Learning: An Introduction},
  author    = {Sutton, Richard S. and Barto, Andrew G.},
  edition   = {2nd},
  publisher = {MIT Press},
  year      = {2018}
}

@article{ham2017scheduling,
  title   = {Flexible Job Shop Scheduling for Parallel Batch Processing Machines with Compatible Job Families},
  author  = {Ham, Andy},
  journal = {Applied Mathematical Modelling},
  volume  = {45},
  pages   = {551--562},
  year    = {2017},
  doi     = {10.1016/j.apm.2017.01.024},
  publisher={Elsevier}
}

@article{ham2018scheduling,
  title={Scheduling of dual resource constrained lithography production: Using CP and MIP/CP},
  author={Ham, Andy},
  journal={IEEE Transactions on Semiconductor Manufacturing},
  volume={31},
  number={1},
  pages={52--61},
  year={2017},
  publisher={IEEE}
}

@article{ham2016twophase,
  title={A practical two-phase approach to scheduling of photolithography production},
  author={Ham, Andy Myoungsoo and Cho, Myeonsig},
  journal={IEEE Transactions on Semiconductor Manufacturing},
  volume={28},
  number={3},
  pages={367--373},
  year={2015},
  publisher={IEEE}
}

@book{monch2011simulation,
  title     = {Production Planning and Control for Semiconductor Wafer Fabrication Facilities: Modeling, Analysis, and Systems},
  author    = {M{\"o}nch, Lars and Fowler, John W. and Mason, Scott J.},
  publisher={Springer Science \& Business Media},
  series    = {Operations Research/Computer Science Interfaces},
  volume    = {52},
  year={2012},
  doi       = {10.1007/978-1-4614-4472-5}
}

@article{fowler2002operations,
  title   = {Grand Challenges in Modeling and Simulation of Complex Manufacturing Systems},
  author  = {Fowler, John W. and Rose, Oliver},
  journal = {Simulation},
  volume  = {80},
  number  = {9},
  pages   = {469--476},
  year    = {2004},
  doi     = {10.1177/0037549704044324}
}

@inproceedings{klemmt2010multistage,
  title={A multistage mathematical programming based scheduling approach for the photolithography area in semiconductor manufacturing},
  author={Klemmt, Andreas and Lange, Jan and Weigert, Gerald and Lehmann, Frank and Seyfert, Jens},
  booktitle={Proceedings of the 2010 Winter Simulation Conference},
  pages={2474--2485},
  year={2010},
  organization={IEEE}
}

@INPROCEEDINGS{milpga_litho,
  author={Chen, Liangchao and Qiao, Yan and Jiang, Wensen and Zhang, Siwei and Wu, NaiQi and Cai, Simian},
  booktitle={2025 International Conference on Networking, Sensing and Control (ICNSC)}, 
  title={Makespan Minimization of Photolithography Machines in Semiconductor Manufacturing}, 
  year={2025},
  pages={70-75},
  organization={IEEE},
  doi={10.1109/ICNSC66229.2025.00022}
}

@article{cp_litho_rolling,
  title={Scheduling with constraint programming in the dynamic and stochastic environment of a semiconductor photolithography area},
  author={Deenen, Patrick C and Akcay, Alp and Adriaensen, Rick AM and Nuijten, Wim PM and Adan, Ivo JBF},
  journal={Flexible Services and Manufacturing Journal},
  pages={1--35},
  year={2026},
  publisher={Springer}
}

@article{datadriven_litho2024,
  title = {Data-driven scheduling for the photolithography process in semiconductor manufacturing},
  journal = {Journal of Industrial and Management Optimization},
  volume = {21},
  number = {3},
  pages = {1946-1963},
  year = {2025},
  issn = {1547-5816},
  doi = {10.3934/jimo.2024157},
  url = {https://www.aimsciences.org/article/id/672345946607952e539659b0},
  author = {Cheng-Ting Huang and Tsung-Jung Hsieh and Bertrand M.T. Lin},
}

@article{fanjulpeyro2019models,
  title = {Models and an exact method for the Unrelated Parallel Machine scheduling problem with setups and resources},
  journal = {Expert Systems with Applications: X},
  volume = {5},
  pages = {100022},
  year = {2020},
  issn = {2590-1885},
  doi = {https://doi.org/10.1016/j.eswax.2020.100022},
  url = {https://www.sciencedirect.com/science/article/pii/S2590188520300019},
  author = {Luis Fanjul-Peyro},
}

@misc{bello2017neural,
  title     = {Neural Combinatorial Optimization with Reinforcement Learning},
  author    = {Bello, Irwan and Pham, Hieu and Le, Quoc V. and Norouzi, Mohammad and Bengio, Samy},
  booktitle = {International Conference on Learning Representations, Workshop Track},
  year      = {2017},
  eprint={1611.09940},
  archivePrefix={arXiv},
  primaryClass={cs.AI},
  url={https://arxiv.org/abs/1611.09940}, 
}

@article{williams1992reinforce,
  title   = {Simple Statistical Gradient-Following Algorithms for Connectionist Reinforcement Learning},
  author  = {Williams, Ronald J.},
  journal = {Machine Learning},
  volume  = {8},
  number  = {3--4},
  pages   = {229--256},
  year    = {1992},
  doi     = {10.1007/BF00992696}
}

@inproceedings{choo2022simulation,
  title     = {Simulation-Guided Beam Search for Neural Combinatorial Optimization},
  author    = {Choo, Jinho and Kwon, Yeong-Dae and Kim, Jihoon and Jae, Jeongwoo and Hottung, Andr{\'e} and Tierney, Kevin and Gwon, Youngjune},
  booktitle = {Advances in Neural Information Processing Systems},
  editor = {S. Koyejo and S. Mohamed and A. Agarwal and D. Belgrave and K. Cho and A. Oh},
  url = {https://proceedings.neurips.cc/paper_files/paper/2022/file/39b9b60f0d149eabd1fff2d7c7d5afc4-Paper-Conference.pdf},
  volume    = {35},
  year      = {2022}
}

@misc{hottung2022efficient,
  title={Efficient Active Search for Combinatorial Optimization Problems}, 
  author={André Hottung and Yeong-Dae Kwon and Kevin Tierney},
  year={2022},
  eprint={2106.05126},
  archivePrefix={arXiv},
  primaryClass={cs.LG},
  url={https://arxiv.org/abs/2106.05126}, 
}

@inproceedings{grinsztajn2024winner,
  title = {Winner Takes It All: Training Performant RL Populations for Combinatorial Optimization},
  author = {Grinsztajn, Nathan and Furelos-Blanco, Daniel and Surana, Shikha and Bonnet, Cl\'{e}ment and Barrett, Tom},
  booktitle = {Advances in Neural Information Processing Systems},
  volume    = {36},
  year      = {2024},
  editor = {A. Oh and T. Naumann and A. Globerson and K. Saenko and M. Hardt and S. Levine},
  pages = {48485--48509},
  publisher = {Curran Associates, Inc.},
  url = {https://proceedings.neurips.cc/paper_files/paper/2023/file/97b983c974551153d20ddfabb62a5203-Paper-Conference.pdf},
}

@inproceedings{nazari2018reinforcement,
  title     = {Reinforcement Learning for Solving the Vehicle Routing Problem},
  author = {Nazari, MohammadReza and Oroojlooy, Afshin and Snyder, Lawrence and Takac, Martin},
  booktitle = {Advances in Neural Information Processing Systems},
  editor = {S. Bengio and H. Wallach and H. Larochelle and K. Grauman and N. Cesa-Bianchi and R. Garnett},
  volume    = {31},
  year      = {2018}
}

@inproceedings{kwon2021matrix,
  title     = {Matrix Encoding Networks for Neural Combinatorial Optimization},
  author    = {Kwon, Yeong-Dae and Choo, Jinho and Yoon, Iljoo and Park, Minah and Park, Duwon and Gwon, Youngjune},
  booktitle = {Advances in Neural Information Processing Systems},
  volume    = {34},
  pages     = {5138--5149},
  year      = {2021}
}

@inproceedings{zhang2020l2d,
  title     = {Learning to Dispatch for Job Shop Scheduling via Deep Reinforcement Learning},
  author = {Zhang, Cong and Song, Wen and Cao, Zhiguang and Zhang, Jie and Tan, Puay Siew and Chi, Xu},
  booktitle = {Advances in Neural Information Processing Systems},
  editor = {H. Larochelle and M. Ranzato and R. Hadsell and M.F. Balcan and H. Lin},
  pages = {1621--1632},
  publisher = {Curran Associates, Inc.},
  url = {https://proceedings.neurips.cc/paper_files/paper/2020/file/11958dfee29b6709f48a9ba0387a2431-Paper.pdf},
  volume = {33},
  year = {2020}
}

@misc{lee2024attention,
  title={Attention-based Reinforcement Learning for Combinatorial Optimization: Application to Job Shop Scheduling Problem}, 
  author={Jaejin Lee and Seho Kee and Mani Janakiram and George Runger},
  year={2024},
  eprint={2401.16580},
  archivePrefix={arXiv},
  primaryClass={cs.AI},
  url={https://arxiv.org/abs/2401.16580}, 
}

@ARTICLE{song2023fjsp,
  author={Song, Wen and Chen, Xinyang and Li, Qiqiang and Cao, Zhiguang},
  journal={IEEE Transactions on Industrial Informatics}, 
  title={Flexible Job-Shop Scheduling via Graph Neural Network and Deep Reinforcement Learning}, 
  year={2023},
  volume={19},
  number={2},
  pages={1600-1610},
  doi={10.1109/TII.2022.3189725},
}

@inproceedings{wang2023fjsp,
  title     = {Hierarchical Policy for Flexible Job Shop Scheduling},
  author    = {Wang, others},
  year      = {2023},
  note      = {TODO: verify full author list, title, and venue -- hierarchical decomposition of FJSP}
}

@article{lei2022multi,
  title   = {Multi-Objective Flexible Job Shop Scheduling with Deep Q-Network and Composite Dispatching Rules},
  author  = {Lei, Kun and others},
  year    = {2022},
  note    = {TODO: verify full author list, journal, and volume}
}

@article{lang2024parallel,
  title   = {Reinforcement Learning for Parallel Machine Scheduling},
  author  = {Lang, others},
  year    = {2024},
  note    = {TODO: verify full author list, title, and venue}
}

@article{pan2021flowshop,
  title   = {Reinforcement Learning for Flow Shop Scheduling},
  author  = {Pan, others},
  year    = {2021},
  note    = {TODO: verify full author list, title, and venue}
}

@article{liu2022dynamic,
  title   = {Reinforcement Learning for Dynamic Scheduling with Stochastic Arrivals},
  author  = {Liu, others},
  year    = {2022},
  note    = {TODO: verify full author list, title, and venue}
}

@article{luo2023mtmarl,
  AUTHOR = {Zhu, Xiaofei and Xu, Jiazhong and Ge, Jianghua and Wang, Yaping and Xie, Zhiqiang},
  TITLE = {Multi-Task Multi-Agent Reinforcement Learning for Real-Time Scheduling of a Dual-Resource Flexible Job Shop with Robots},
  JOURNAL = {Processes},
  VOLUME = {11},
  YEAR = {2023},
  NUMBER = {1},
  ARTICLE-NUMBER = {267},
  URL = {https://www.mdpi.com/2227-9717/11/1/267},
  ISSN = {2227-9717},
  DOI = {10.3390/pr11010267}
}

@article{waschneck2018optimization,
  title = {Optimization of global production scheduling with deep reinforcement learning},
  journal = {Procedia CIRP},
  volume = {72},
  pages = {1264-1269},
  year = {2018},
  note = {51st CIRP Conference on Manufacturing Systems},
  issn = {2212-8271},
  doi = {https://doi.org/10.1016/j.procir.2018.03.212},
  url = {https://www.sciencedirect.com/science/article/pii/S221282711830372X},
  author = {Bernd Waschneck and André Reichstaller and Lenz Belzner and Thomas Altenmüller and Thomas Bauernhansl and Alexander Knapp and Andreas Kyek},
}

@article{park2020semiconductor,
  title={A reinforcement learning approach to robust scheduling of semiconductor manufacturing facilities},
  author={Park, In-Beom and Huh, Jaeseok and Kim, Joongkyun and Park, Jonghun},
  journal={IEEE Transactions on Automation Science and Engineering},
  volume={17},
  number={3},
  pages={1420--1431},
  year={2019},
  publisher={IEEE},
  % note    = {TODO: verify full citation}
}

@article{wang2024semiconductor,
  title={A novel carbon reduction engineering method-based deep Q-learning algorithm for energy-efficient scheduling on a single batch-processing machine in semiconductor manufacturing},
  author={Kong, Min and Wang, Weizhong and Deveci, Muhammet and Zhang, Yajing and Wu, Xuzhong and Coffman, D'Maris},
  journal={International Journal of Production Research},
  volume={62},
  number={18},
  pages={6449--6472},
  year={2024},
  publisher={Taylor \& Francis},
  % note    = {TODO: verify full citation}
}

@article{lee2022drl,
  title = {Deep reinforcement learning based scheduling within production plan in semiconductor fabrication},
  journal = {Expert Systems with Applications},
  volume = {191},
  pages = {116222},
  year = {2022},
  issn = {0957-4174},
  doi = {https://doi.org/10.1016/j.eswa.2021.116222},
  url = {https://www.sciencedirect.com/science/article/pii/S0957417421015359},
  author = {Young Hoon Lee and Seunghoon Lee},
}

@inproceedings{zhang2023rl_litho,
  title     = {A Reinforcement Learning Approach for Improved Photolithography Schedules},
  author    = {Zhang, Tianming and Kabak, Kamil Erkan and Heavey, Cathal and Rose, Oliver},
  booktitle = {2023 Winter Simulation Conference},
  year      = {2023},
  doi       = {10.1109/WSC60868.2023.10408616}
}

@inproceedings{tdqn_litho,
  title={A Real-time Multi-objective Scheduling Method for Wafer Lithography Zone Based on Two-stage Deep Reinforcement Learning},
  author={Jin, Keshan and Wu, Lihui},
  booktitle={2025 4th International Conference on Advanced Manufacturing Technology and Manufacturing System (ICAMTMS)},
  pages={22--27},
  year={2025},
  organization={IEEE}
  % note   = {TODO: Complete this entry with full citation details -- policy-level + execution-level DQN}
}

@article{wu2026itddqn,
  author = {Lihui Wu and Keshan Jin and Jinming Shi and Jie Zhang and Junliang Wang},
  title = {A real-time wafer lithography area scheduling approach integrating transformer with double deep Q-network},
  journal = {Enterprise Information Systems},
  volume = {20},
  number = {2},
  pages = {2616679},
  year = {2026},
  publisher = {Taylor \& Francis},
  doi = {10.1080/17517575.2026.2616679},
  URL = { 
          https://doi.org/10.1080/17517575.2026.2616679
  },
  eprint = { 
          https://doi.org/10.1080/17517575.2026.2616679
  }
  note    = {Published January 2026; TODO: verify full citation details}
}

@article{qpso_lithoetch,
  title = {Q-learning enhanced multi-objective particle swarm optimization for photolithography-etching scheduling in semiconductor manufacturing},
  journal = {Expert Systems with Applications},
  volume = {301},
  pages = {130506},
  year = {2026},
  issn = {0957-4174},
  doi = {https://doi.org/10.1016/j.eswa.2025.130506},
  url = {https://www.sciencedirect.com/science/article/pii/S0957417425041211},
  author = {Youda Jiang and Fajun Yang and Chao Li},
}

@inproceedings{graphrl_litho,
    title={Graph-Based Reinforcement Learning for Dynamic Photolithography Scheduling},
  author={Cho, Sang-Hyun and Jeong, Sohyun and Park, Jimin and Choi, Boyoon and Han, Paul and Kim, Hyun-Jung},
  booktitle={2025 Winter Simulation Conference (WSC)},
  pages={1--12},
  year={2025},
  organization={IEEE},
  % note   = {TODO: Complete this entry with full citation details -- display manufacturing context, considers mask locations and transfer times}
}

@inproceedings{velickovic2018graph,
  title     = {Graph Attention Networks},
  author    = {Veli{\v{c}}kovi{\'c}, Petar and Cucurull, Guillem and Casanova, Arantxa and Romero, Adriana and Li{\`o}, Pietro and Bengio, Yoshua},
  booktitle = {International Conference on Learning Representations},
  year      = {2018}
}

@article{bertsekas1999rollout,
  title   = {Rollout Algorithms for Combinatorial Optimization},
  author  = {Bertsekas, Dimitri P. and Tsitsiklis, John N. and Wu, Cynara},
  journal = {Journal of Heuristics},
  volume  = {3},
  number  = {3},
  pages   = {245--262},
  year    = {1997},
  doi     = {10.1023/A:1009635226865}
}

@techreport{asml2024annual,
  title       = {Annual Report 2024},
  author      = {{ASML Holding N.V.}},
  institution = {ASML Holding N.V.},
  year        = {2024},
  url         = {https://www.asml.com/en/investors/annual-report/2024}
}

@article{lee2002bottleneck,
  title   = {Experimental Study on Input and Bottleneck Scheduling
             for a Semiconductor Fabrication Line},
  author  = {Lee, Young Hoon and Park, Jungbok and Kim, Sooyoung},
  journal = {IIE Transactions},
  volume  = {34},
  number  = {2},
  pages   = {179--190},
  year    = {2002},
  doi     = {10.1023/A:1011948031373}
}

@article{lee2024lithography,
  title   = {Lithography Reticle Scheduling in Semiconductor Manufacturing},
  author  = {Lee, Chia-Yen and Wu, Cheng-Man and Hsu, Chia-Yi and
             Xie, Hui-Hua and Fang, Yu-Hsueh},
  journal = {Engineering Optimization},
  volume  = {56},
  number  = {11},
  pages   = {1826--1844},
  year    = {2024},
  doi     = {10.1080/0305215X.2023.2285416}
}

@inproceedings{iklassov2023curriculum,
  title     = {On the Study of Curriculum Learning for Inferring Dispatching
               Policies on the Job Shop Scheduling},
  author    = {Iklassov, Zangir and Medvedev, Dmitrii and
               De Retana, Ruben and Takac, Martin and Elkind, Edith},
  booktitle = {Proceedings of the Thirty-Second International Joint
               Conference on Artificial Intelligence (IJCAI)},
  pages     = {5350--5358},
  year      = {2023},
  doi       = {10.24963/ijcai.2023/594}
}

@article{kayhan2023rl_survey,
  title   = {Reinforcement Learning Applications to Machine Scheduling
             Problems: A Comprehensive Literature Review},
  author  = {Kayhan, Behice Meltem and Yildiz, Gokalp},
  journal = {Journal of Intelligent Manufacturing},
  volume  = {34},
  number  = {3},
  pages   = {905--929},
  year    = {2023},
  doi     = {10.1007/s10845-021-01847-3}
}

@article{hu2025grldrc,
  title   = {Graph-Based Deep Reinforcement Learning for Dynamic Scheduling
             of Flexible Job-Shop Considering Worker Fatigue and Multi-Skill
             Factors},
  author  = {Hu, Yiwen and Zhang, Zequn and Chen, Jie and Tang, Dunbing and
             Cai, Qixiang},
  journal = {Applied Soft Computing},
  volume  = {184},
  pages   = {113712},
  year    = {2025},
  doi     = {10.1016/j.asoc.2025.113712}
}


\begin{IEEEbiography}[{\includegraphics[width=1in,height=1.25in,clip,keepaspectratio]{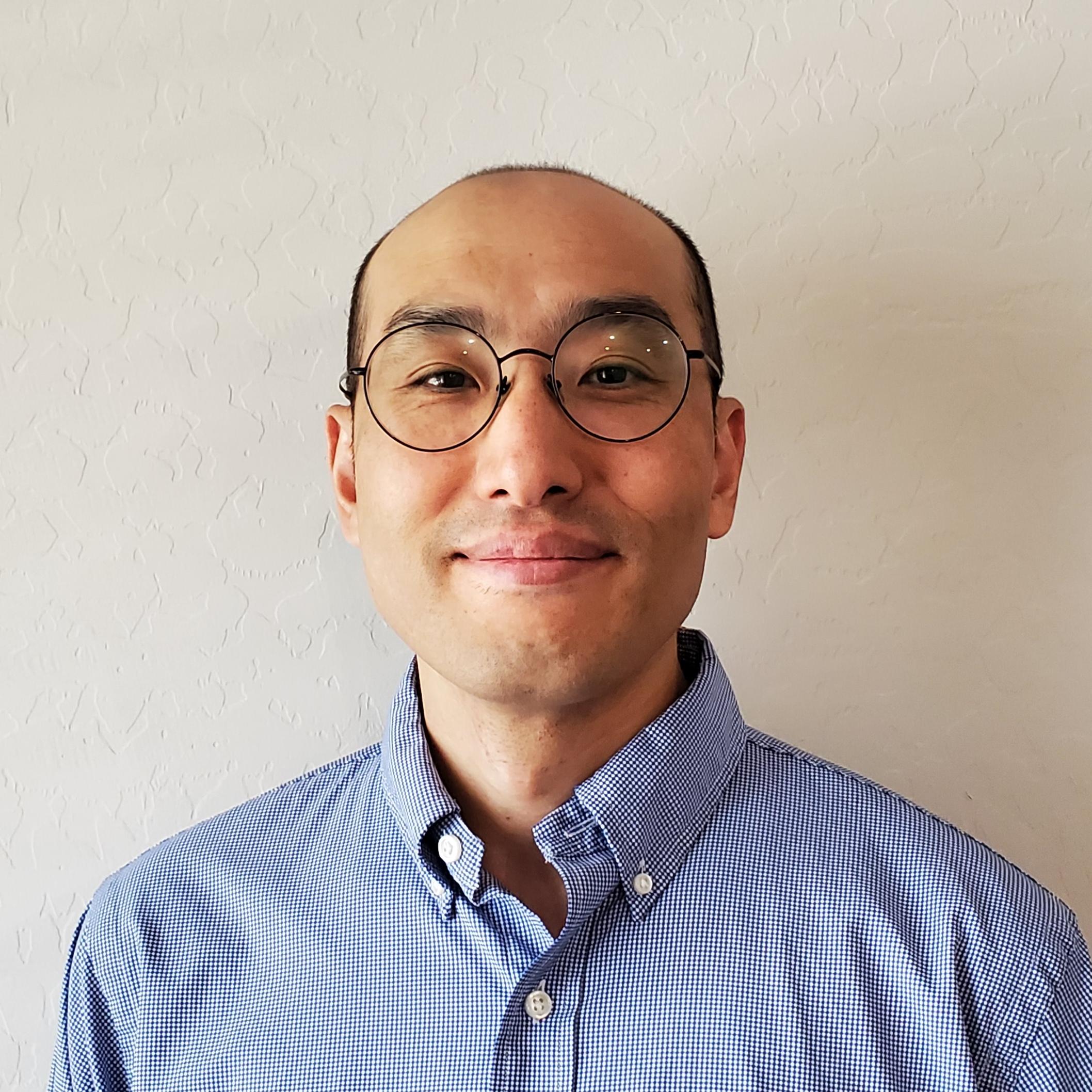}}]{Jaejin Lee}
is a data scientist at Intel Corporation. He received the M.S. degree in Operations Research and Industrial Engineering from the University of Texas at Austin and the Ph.D. degree in Industrial Engineering from Arizona State University. His research interests include reinforcement learning for combinatorial optimization, dynamic resource allocation, and decision-making under uncertainty with applications in semiconductor industry.
\end{IEEEbiography}
\begin{IEEEbiography}[{\includegraphics[width=1in,height=1.25in,clip,keepaspectratio]{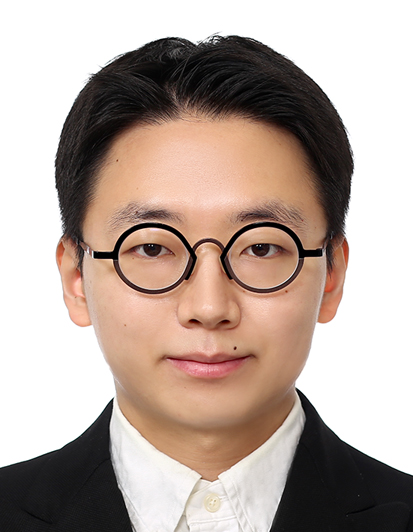}}]{Woosang Cho}
is currently pursuing the Ph.D. degree in computer science with the School of Computing and Augmented Intelligence, Arizona State University, Tempe, AZ, USA. His current research interests include reinforcement learning, combinatorial optimization, causal inference, and fairness in machine learning.
\end{IEEEbiography}
\begin{IEEEbiography}[{\includegraphics[width=1in,height=1.25in,clip,keepaspectratio]{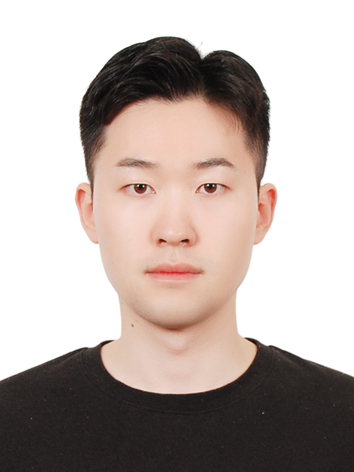}}]{Kabsoo Jang}
is a Ph.D. student in Industrial Engineering, Arizona State University. He received M.S. degree in Industrial and Management Engineering, Hanyang University. His research interests include building AI systems that integrate models, agents and optimization to improve complex industrial decision-making.
\end{IEEEbiography}
\begin{IEEEbiography}[{\includegraphics[width=1in,height=1.25in,clip,keepaspectratio]{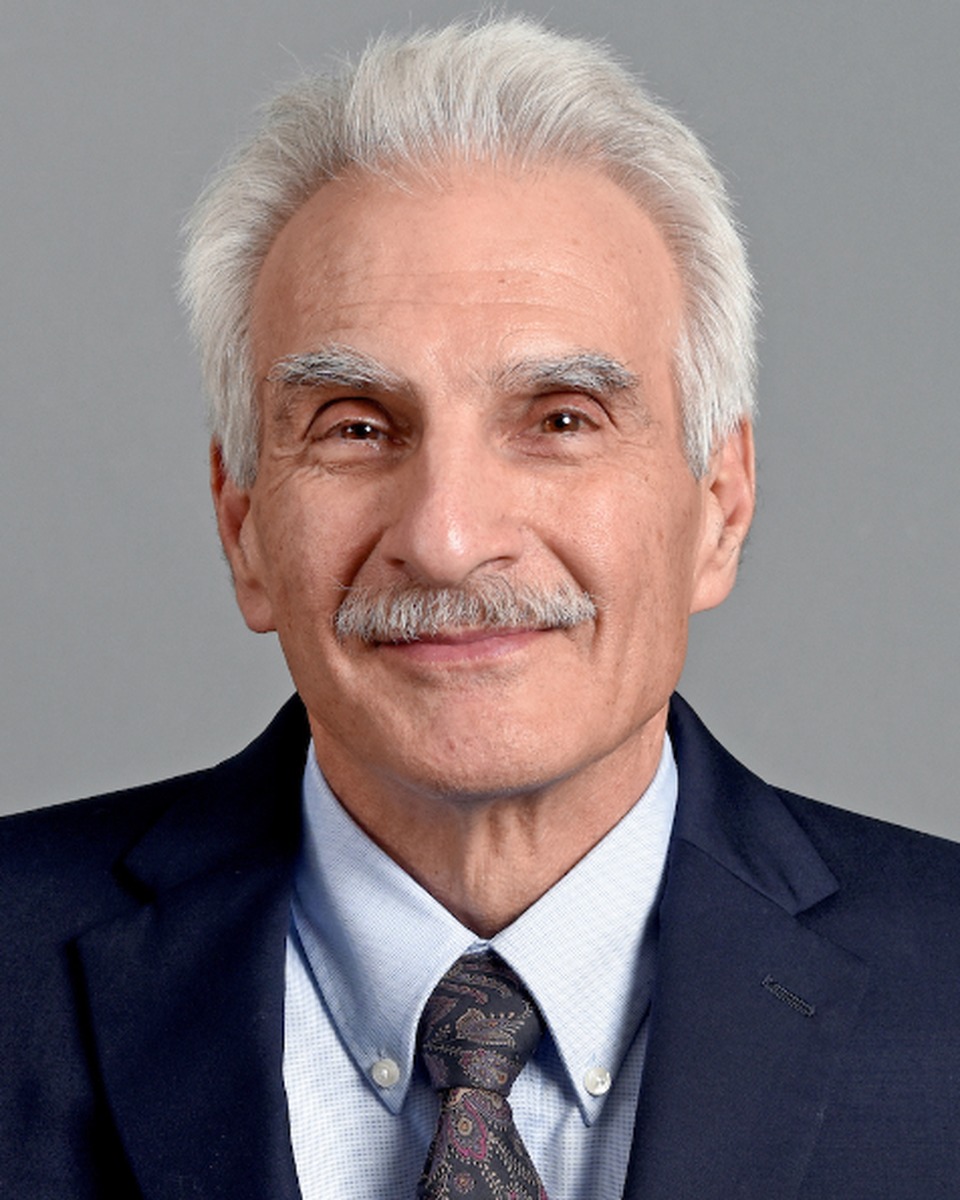}}]{George Runger}
is a Professor in the School of Computing and Augmented Intelligence at Arizona State University. He researches analytical methods for knowledge generation and data-driven improvements in organizations. He focuses on machine learning for large, complex data, and real-time analysis, with applications to surveillance, decision support, and population health. Previously, he was a senior engineer and technical leader for data analytics projects at IBM. He holds degrees in industrial engineering and statistics. He was the inaugural department editor for healthcare informatics for ISIE Transactions on Healthcare Systems Engineering.
\end{IEEEbiography}

\EOD
\end{document}